%% file: main.tex
\documentclass[letterpaper]{article}
\usepackage[preprint]{aaai2027}

\usepackage[hyphens]{url}
\usepackage{graphicx}
\usepackage{natbib}
\usepackage{caption}
\usepackage{algorithm}
\usepackage{algorithmic}

\usepackage{booktabs}
\usepackage{xcolor}

\usepackage{amsmath,amssymb,amsthm}
\definecolor{oursshade}{RGB}{220,230,241}
\usepackage{makecell}
\usepackage{multirow}
\usepackage{colortbl}
\newtheorem{proposition}{Proposition}
\newtheorem{assumption}{Assumption}
\newtheorem{definition}{Definition}

\newcommand{\eps}{\varepsilon}
\newcommand{\R}{\mathbb{R}}
\newcommand{\stdv}[1]{{\scriptsize$\pm$#1}}

\title{Zero-Shot Control from Latent World Models via Compiled Transition Memory}
\input{authors}

\begin{document}
\maketitle

\begin{abstract}
Control with JEPA-style world models, learned from reward-free data, is typically realized by test-time planning: a planner rolls out the frozen predictor to optimize an action sequence for each task. This compounds prediction error over long horizons and cannot tell in advance whether the data supports a path to the goal. Recent work eases this planning by reshaping representations, adapting models online, or amortizing search into a policy, yet all still estimate occupancies by rollout. We propose JEPA-CTS, a compile-then-solve control interface built on the insight that latent geometry can define the state equivalences that make recorded transitions composable, while recorded evidence alone defines connectivity. This compilation produces a support-restricted empirical Markov Decision Process (MDP), a compiled transition memory whose attainable occupancy set is fixed once and reused across tasks. Concretely, JEPA-CTS merges observations within a calibrated latent radius into abstract states and admits only recorded action-labeled transitions as edges, so every policy on the compiled MDP concatenates recorded behavior. This task-independent transition structure enables zero-shot task transfer: each new task need only be expressed as a node-level reward and solved with a single value-iteration solve, without additional training. The same evidence-grounded connectivity exposes supported reachability before execution, while JEPA-CTS restricts the frozen predictor to single-step grounding, thereby replacing per-task rollout search within empirical support and avoiding horizon-dependent prediction error. Experiments across four frozen JEPA backbones and four pixel-control domains show that JEPA-CTS achieves higher success rates than its matched benchmark in all 16 backbone--domain settings, while handling diverse goal specifications and task objectives without additional training. In a latent-distance trap, JEPA-CTS improves success from $2.5\%$ to $45.7\%$ and reduces the lure rate from $62.3\%$ to $16.7\%$.
Code is available at \url{https://github.com/fndrkanlayte/jepa_cts}.
\end{abstract}

\section{Introduction}

Latent world models in the JEPA family~\citep{DBLP:journals/corr/abs-2306-02572,DBLP:journals/tmlr/BardesGPCRLAB24,DBLP:journals/corr/abs-2403-00504,tdmpc2,lewm2026,dinowm2024,pldm2025} are trained to predict in representation space rather than to reconstruct observations. From reward-free data alone, a frozen encoder and an action-conditioned predictor can therefore forecast how the world evolves under an action. The promise for control is amortization: pretraining is paid once, without rewards, and any downstream goal should then require no further training~\citep{lewm2026,dinowm2024}. In practice, however, only the pretraining is amortized, and the control is still computed at test time by planning. For each new task, a planner encodes the goal and optimizes an action sequence by sampling~\citep{rubinstein1999cem,williams2017model} or by differentiating through the predictor, rolling it out step by step to score each candidate. Such planning carries three structural costs. Nothing computed for one goal carries over to the next, so the full search is repeated for every task. As the predictor is rolled out, its error compounds with depth, keeping the reliable planning horizon short even when the data records a longer path~\citep{asadi2018lipschitz, janner2019mbpo, lambert2022compounding}. And because planning never consults what the data can reach, it cannot certify beforehand whether the data supports any path to the goal.
\begin{figure}[!t]
\centering
\includegraphics[width=  \columnwidth]{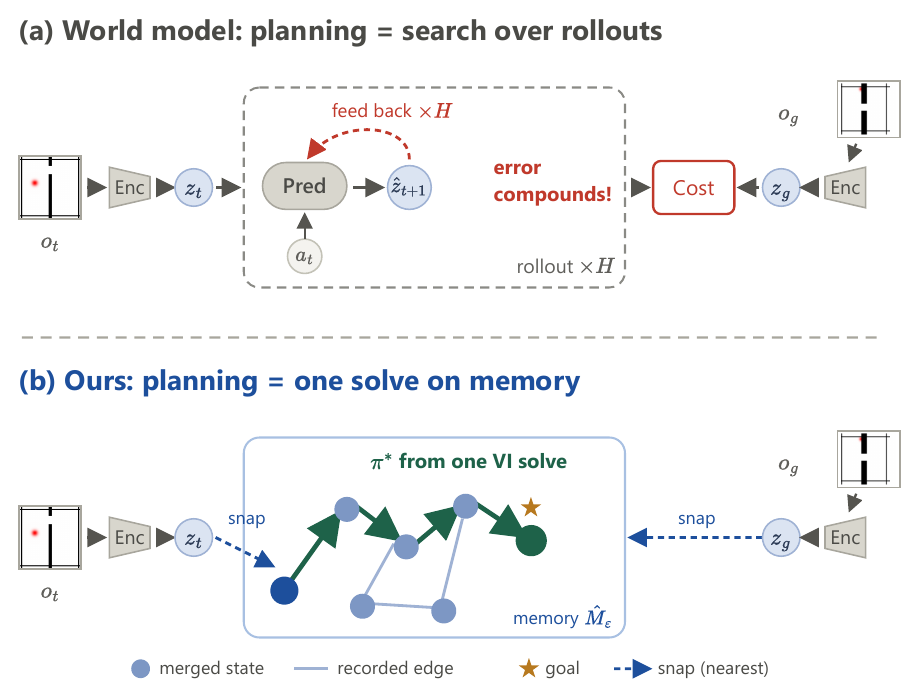}
  \caption{From rollout planning to compile-then-solve. (a)~Planning as search over rollouts compounds predictor error over the horizon. (b)~JEPA-CTS makes planning one solve over recorded memory, with no rollout.}
\label{fig:overview}
\end{figure}

Recent work addresses these costs at three points in the planning pipeline. On the representation side, temporal straightening~\citep{straightening2026} adds a curvature regularizer so gradient-based planners descend a better-conditioned landscape. On the model side, AdaJEPA~\citep{adajepa2026} updates the predictor online from each observed transition before replanning. On the search side, IMWM~\citep{gao2026imwm} pairs the planner with a learned intuition model that seeds proposals from retrieval and reweights the rollout cost, GC-IDM~\citep{gcidm2026} amortizes search into a policy, and search-in-memory~\citep{zswm2025} replaces predictor rollouts with retrieval over nearby latents. These approaches reshape, adapt, accelerate, or amortize the planning, but each new task still triggers its own search, adaptation, or retrieval over the model. None of them compiles the recorded transitions once into a reusable, reward-independent transition operator that many tasks can share.

We introduce JEPA-CTS (Compile-Then-Solve), which keeps the same frozen JEPA world model but no longer rolls its predictor forward (Fig.~\ref{fig:overview}). It compiles its encoded observations and recorded transitions, once, into a support-restricted empirical MDP, then solves each task on this compiled transition memory and acts by retrieval. Compilation assigns two roles: the encoder's geometry decides only which observations share an abstract state, merging those within a calibrated latent radius $\eps$, while the recorded transitions alone decide connectivity, admitting an edge only where a transition was recorded, so every policy concatenates recorded behavior. The frozen predictor grounds single steps but is never rolled out. Keeping the metric out of connectivity is the crux, because latent proximity does not imply reachability: two nearby latents can lie across a wall, so a proximity edge would route value over a barrier the data never crossed. An offline audit that no abstract state straddles such a barrier keeps reachability faithful (Prop.~\ref{prop:faithful}). Built once and reward-independent, this compiled MDP addresses the three costs. Each new task is a node-level reward, and a single value-iteration solve returns the policy optimal on the compiled MDP (Prop.~\ref{prop:equiv}), replacing per-task search with dynamic programming. The policy's successor measure is computed in closed form rather than fitted, the reward-to-value interface of zero-shot RL. Because value propagates rather than the predictor, predictor error no longer compounds with the horizon. Execution retrieves and replays recorded actions, and an offline reachability oracle flags unsupported goals before acting. Our contributions are:

\begin{itemize}

\item We propose JEPA-CTS, a compile-then-solve controller for frozen latent world models: it compiles encoder states and recorded transitions once into an empirical MDP, using latent geometry only for state equivalence and recorded evidence only for connectivity, then solves each new task, a node-level reward, by one value-iteration solve.

\item We prove that, conditional on the learned abstraction, recorded-evidence connectivity does not fabricate reachability (Prop.~\ref{prop:faithful}) and the per-task solve is optimal on the compiled MDP, its successor measure computed rather than fitted (Prop.~\ref{prop:equiv}). Faithfulness and a task's support are both decidable offline, before any rollout.

\item Across four frozen JEPA backbones and four pixel-control domains, JEPA-CTS outperforms rollout-based planning on the same representations in all 16 backbone--domain settings, at a fraction of the per-decision compute, reused across tasks. In a latent-distance trap, it improves success from $2.5\%$ to $45.7\%$ and cuts the lure rate from $62.3\%$ to $16.7\%$.

\end{itemize}

\section{Related Work}

\paragraph{Latent world models and planning over them.}
JEPA-style latent world models such as LeWM, DINO-WM, and PLDM control by rolling the predictor forward to optimize an action sequence for each task~\citep{lewm2026,dinowm2024,pldm2025}. Recent variants reshape, adapt, or amortize this planning~\citep{straightening2026,adajepa2026,gao2026imwm,gcidm2026,zswm2025}, most keeping a predictor rollout or a per-task search in the test-time loop, whereas JEPA-CTS compiles the transitions once and solves each reward by value iteration on the shared graph. Among these, GC-IDM~\citep{gcidm2026} comes nearest, amortizing goal-reaching on the same frozen backbone into a trained goal-conditioned policy, a reward-specific mapping rather than the reward-independent operator compiled here.

\paragraph{Non-parametric and graph-based control.}
Closer are non-parametric and graph controllers: kernel-based RL, state abstraction, and episodic control aggregate over neighbors~\citep{ormoneit2002kbrl,barreto2011kbsf,li2006abstraction,ferns2004bisim,abel2016abstraction,mfec2016,nec2017}, while SoRB, SGM, PALMER, and GAS infer waypoint connectivity from learned distance or reachability metrics~\citep{sorb2019,sgm2020,palmer2022,gas2025}. Closest, VMG solves a recorded-edge graph by value iteration~\citep{vmg2023}, but with learned-model clustering for a single offline task. JEPA-CTS instead audits its calibrated-radius merges so none crosses a dynamic separation, reusing one support-faithful graph for arbitrary rewards.

\paragraph{Zero-shot RL and successor measures.}
Successor representations encode future occupancy under a fixed policy, allowing rewards to be evaluated without relearning~\citep{dayan1993sr,barreto2017sf}. Forward--backward representations and TD-JEPA learn this interface~\citep{touati2021fb,tdjepa2025}, while PSM describes achievable occupancies geometrically~\citep{psm2024}. JEPA-CTS computes the corresponding empirical successor measure rather than fitting it.

\section{Preliminaries}
\label{sec:prelim}
We study goal-directed control from pixel observations in the offline, reward-free setting. We are given a dataset $\mathcal{D}=\{\tau_i\}$ of trajectories of observations $o\in\mathcal{O}$ and actions. At test time a task is specified by a reward $r$: a goal image, labeled samples $\{(s_i,r_i)\}$, or a programmatic function, and the agent must maximize discounted return under $r$ without further training or task-specific optimization (the zero-shot setting).

A \emph{JEPA-style latent world model} is a triple: a frozen encoder $\phi:\mathcal{O}\to\R^{d_z}$ mapping an observation to a latent $z=\phi(o)$, an action-conditioned predictor $\hat z_{t+1}\approx\mathrm{pred}(z_t,a)$, and reward-free trajectory data. One model step spans $\kappa$ environment steps and consumes the action block $a_{t:t+\kappa}$, the quantity $\kappa$ that Eq.~\eqref{eq:edges} below uses to define recorded edges. JEPA-CTS consumes any frozen model of this triple that passes the offline gates of Sec.~\ref{sec:analysis}. Our primary instance is the frozen LeWM model~\citep{lewm2026}, whose SIGReg isotropy regularizer is intended to make a single L2 radius meaningful at task scales. We verify this via the offline gates rather than assume it.

For a policy $\pi$ with state-transition operator $P_\pi$ and discount $\gamma\in(0,1)$, the \emph{successor measure} $M^\pi=\sum_{t\ge0}\gamma^t P_\pi^t=(I-\gamma P_\pi)^{-1}$ gives, from each state, the expected discounted occupancy of every future state, and any reward's value reads off it linearly, $V^\pi=M^\pi r$~\citep{dayan1993sr,barreto2017sf}. Computing this successor measure once and then evaluating each new reward by such a read-out is the reward-to-value interface of zero-shot RL, shared by forward--backward~\citep{touati2021fb}, TD-JEPA~\citep{tdjepa2025}, and proto successor measures~\citep{psm2024}.

\section{Method: JEPA-CTS}
\label{sec:method}

\begin{figure*}[t]
\centering
\includegraphics[width=0.99\textwidth]{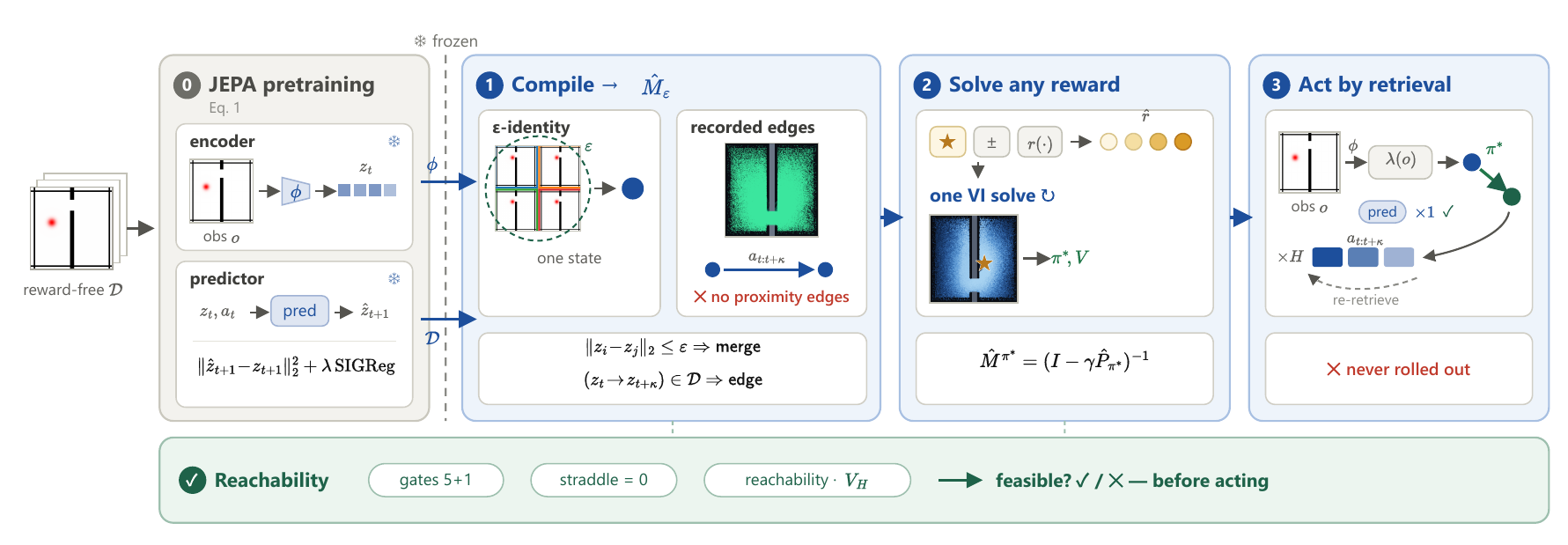}
\caption{\textbf{JEPA-CTS: compile, solve, act.} From a frozen JEPA encoder and predictor, $\eps$-close latents merge and recorded $\kappa$-transitions become edges (no proximity edges), building the empirical MDP $\hat{M}_\eps$. Any reward is then a node reward solved by one value iteration for $\pi^\star$ and executed by retrieval, never rolling out the predictor. Offline gates (straddle, reachability, $V_H$) certify feasibility before acting.}
\label{fig:method}
\end{figure*}

JEPA-CTS (Fig.~\ref{fig:method}) takes no gradient steps: all learning lives upstream in the frozen model, and decision-making is non-parametric on top of it. It needs only that the latents be dynamics-aware and reasonably isotropic, properties the offline gates of Sec.~\ref{sec:analysis} test directly. Our primary instance inherits it from the upstream pretraining of LeWM~\citep{lewm2026},
\begin{equation}\label{eq:ssl}
\mathcal{L}(\phi,\mathrm{pred})\;\triangleq\;
\bigl\lVert \mathrm{pred}(z_t,a_t)-z_{t+1}\bigr\rVert_2^2
\;+\;\lambda\,\mathrm{SIGReg}(Z),
\end{equation}
whose prediction and SIGReg terms target exactly these two properties. The recipe is replaceable: any frozen encoder that passes the gates can back JEPA-CTS.

\subsection{Compiling Memory into an Empirical MDP}
\label{sec:compile}

The memory is the full set of encoded transitions, $z_i\triangleq\phi(o_i)$ for frame $i$ of trajectory $\tau(i)$. Compiling it is a non-parametric \emph{state abstraction} under the calibrated metric.

\paragraph{$\eps$-identity (abstraction).}
The latent metric decides only when two frames count as the same abstract state. Fix $\eps>0$ and let
$\mathcal{G}_\eps$ be the graph on frames with an undirected edge whenever
$\lVert z_i-z_j\rVert\le\eps$. Abstract states $\mathcal{N}$ (the nodes of the empirical MDP) are the
connected components of $\mathcal{G}_\eps$, with abstraction map $\nu$ and
centroids $c(u)$. Connected components form a single-linkage merge, so in principle a chain of nearby frames could merge distant states. The realized merge spread $\rho_\eps$ (below) measures exactly this, and the offline gates reject any graph where it grows too large. Consecutive latents within a trajectory are close for uninteresting temporal reasons, so the useful scale is set from independent visits instead:
\begin{equation}\label{eq:eps}
\eps_q \;\triangleq\;
\mathrm{Quantile}_q\Bigl(\bigl\{\,\min_{j:\,\tau(j)\neq\tau(i)}
\lVert z_i - z_j\rVert \,\bigr\}_{i}\Bigr),
\end{equation}
the $q$-quantile of cross-trajectory 1-NN distances, the method's only
structural hyperparameter, selected offline by the rule below.

We select the smallest $q$ whose offline reachability oracle covers ${\ge}90\%$ of sampled start--goal pairs with zero wall-straddling merges, applied once per task distribution.

\paragraph{Real-transition edges: the split from kernel-based RL.}
The second role of the data is to define which abstract-state transitions are legal. The edge multiset is
\begin{equation}\label{eq:edges}
\mathcal{E} \,\triangleq\,
\bigl\{\, e=\bigl(\nu(t)\!\to\!\nu(t{+}\kappa),\; a_e\!=\!a_{t:t+\kappa}\bigr)
\;:\; \tau(t)=\tau(t{+}\kappa) \bigr\},
\end{equation}
and $A(u)\subseteq\mathcal{E}$ are the out-edges of $u$. Equation \eqref{eq:edges} is the only place dynamics enters, and it contains no nearest-neighbor term: \emph{neighbors decide identity, not dynamics}. This is the deliberate inverse of kernel-based RL, which instead \emph{interpolates} the next-state distribution as a kernel average over neighboring samples \citep{ormoneit2002kbrl}. Under~\eqref{eq:edges} every edge occurred in the data, so every plan concatenates behaviors that actually happened, joined only at states the encoder cannot distinguish. This evidence-only connectivity is what makes the reachability oracle faithful (Prop.~\ref{prop:faithful}).
\begin{definition}[Empirical MDP]\label{def:emdp} $\hat M_\eps\triangleq(\mathcal{N},\{A(u)\}_{u\in\mathcal{N}},\gamma)$, where selecting $e\in A(u)$ transitions deterministically to its
recorded endpoint $v(e)$.
\end{definition}
Each edge is an action \emph{instance}: a node visited many times offers everything ever done from it. The resulting $\hat M_\eps$ is deterministic by construction. We assume the environment's latent dynamics are deterministic too, so each recorded transition is the true outcome of its action block, and the stochastic case would need distributional edges. The remaining stochasticity, induced by aliasing within a merged state, is not modeled but bounded as an $O(\rho_\eps)$ error term, with $\rho_\eps$ the realized merge spread.

\paragraph{Faithfulness: the graph does not over-connect.}
Let $\mathrm{Reach}^*(A)$ be the latents reachable from $A$ under the true dynamics. Call $A,B$ \emph{dynamically separated} when $B\cap\mathrm{Reach}^*(A)=\varnothing$ (e.g.\ two rooms joined only by a
doorway). A merge \emph{respects} the separation if no abstract state straddles $\mathrm{Reach}^*(A)$ and its complement.
\begin{proposition}[Recorded edges do not fabricate reachability]
\label{prop:faithful}
If $A,B$ are dynamically separated and the merge respects the separation,
then $\hat M_\eps$ has no directed path from a node in $A$ to a node in
$B$; hence a reward supported on $B$ induces $\hat V\equiv0$ on $A$.
\end{proposition}
In words, empirical reachability is contained in true reachability across any respected barrier, so $\hat M^{\pi}=(I-\gamma\hat P_\pi)^{-1}$ places zero occupancy mass on unreachable states: a reduction of the occupancy
program to its support. A metric-imputed edge across the same barrier would instead overestimate value by at least $R_B(\gamma-\gamma^{\Delta})$ at shortcut depth $\Delta$. The straddle count is the single offline check that forbids this, computed against the position labels these benchmarks provide. A deployment without such labels would need a proxy for the same check, which we leave open.

\subsection{Zero-Shot Solving}
\label{sec:inference}

\paragraph{Successor measures on the compiled MDP.}
For any deterministic edge policy $\pi$ with node transition matrix
$\hat P_\pi$, the empirical successor measure and the induced values
are
\begin{equation}\label{eq:sm}
\hat M^{\pi}\,\triangleq\,\textstyle\sum_{t\ge0}\gamma^t\,\hat P_\pi^{\,t}
\;=\;(I-\gamma \hat P_\pi)^{-1},
\qquad
\hat V^{\pi} \;=\; \hat M^{\pi}\hat r ,
\end{equation}
the closed-form counterpart of $V^\pi=M^\pi r$ in \citet{psm2024}: the same
reward-to-value interface as FB, TD-JEPA, and PSM, with the learned
successor measure replaced by a sparse matrix identity.

\paragraph{Value iteration.}
Optimal values obey the Bellman recursion
\begin{equation}\label{eq:vi}
V(u) \;=\; \max_{e\in A(u)} \bigl[\,\hat r(v(e)) + \gamma\,V(v(e))\,\bigr],
\end{equation}
run as sparse value iteration at $O(|\mathcal{E}|)$ per sweep: seconds per
reward, cached thereafter. With absorbing goal nodes \eqref{eq:vi} computes
the discounted shortest path. Unlike rollout-based planning on the same world
model~\citep{lewm2026}, it does so by propagating value globally over the
entire memory at once.

\begin{proposition}[Optimality on the empirical MDP]\label{prop:equiv}
The fixed point of \eqref{eq:vi} attains the optimum of the empirical
occupancy-measure LP; its maximizers include a vertex
of $\widehat{\mathcal{D}}_\eps$, and the vertices are precisely the
occupancy measures of deterministic edge policies, the empirical
counterpart of the PSM polytope of \citet{psm2024}.
\end{proposition}

For the greedy $\pi^\star$ the value-iteration fixed point equals the
empirical successor-measure value of \eqref{eq:sm}, not merely the LP
optimum, up to the standard first-reward reindexing
$\hat M^{\pi^\star}\hat r=\hat r+\gamma\hat V$. This greedy policy selects
one recorded out-edge per node, computed for all nodes at once independent
of the start, and realized by support-restricted action-block replay
(approximate under localization error). Because each task is solved before
acting, a thin $V_H(\text{start})$ (the $H$-step finite-horizon value at the
start node) flags an infeasible task before any
rollout.

\paragraph{Reward interfaces.}
All specifications reduce to a node-level reward,
\begin{equation}\label{eq:reward}
\hat r(u) \triangleq
\begin{cases}
\mathbf{1}\bigl\{\lVert c(u)-z_g\rVert\le\eps\bigr\}
& \text{goal image (absorbing)},\\[2pt]
\sum_{i\in N_k(u)} w_i\, r_i
& \text{labeled samples ($k$-NN)},\\[2pt]
r\bigl(c(u)\bigr)
& \text{programmatic},
\end{cases}
\end{equation}
and nothing downstream distinguishes them: the same compiled memory accepts
any node-level reward, and whether closed-loop execution \emph{realizes} it
is itself offline-decidable. A kernel-weighted (soft $k$-NN) variant of the
labeled-samples interface covers dense distance rewards, so these three
cases exhaust the encodings we evaluate.

\paragraph{Error within a state.}
Faithfulness controls the graph's topology. The residual error is aliasing within an abstract state. Under a Lipschitz assumption on the reward and value, the node-value error decomposes into two offline-computable terms: an aliasing term $(L_r{+}2L_V)\rho_\eps/(1{-}\gamma)$, where $\rho_\eps$ is the measured merge spread, and a coverage deficit $C_{\mathrm{cov}}$, which is what the reachability oracle measures. At test time, snapping a new observation to a node adds a further $L_V(\rho_\eps{+}\delta(o))$, whose $\delta(o)$ is self-flagging. When both terms are small the task is in support, and $\rho_\eps$ and $\delta(o)$ then set the representation-precision ceiling. A diverging $C_{\mathrm{cov}}$ instead means the task is out of support, which $V_H$ flags before acting. Velocity-defined rewards on velocity-partial latents violate the Lipschitz assumption, and the qvel spread flags them offline.

\paragraph{The predictor's role.}
JEPA-CTS keeps the full JEPA-style triple rather than discarding the
predictor. It gives the predictor two restricted jobs and not a third.
First, at compilation time, a sixth offline gate audits each recorded edge
for single-step consistency, comparing the predictor's forecast against the
recorded successor,
\begin{equation}\label{eq:predaudit}
\lVert\mathrm{pred}(c(u),a_e)-c(v(e))\rVert,
\end{equation}
evaluated at the source centroid (an $O(\rho_\eps)$ approximation to any
member latent). Its residual distribution, read against the merge radius
$\eps$, audits the one-step realizability of every edge before any rollout.
The five encoder gates that precede it (position-probe $R^2$,
cross-trajectory 1-NN scale, merge spread, wall-straddle count, oracle
reachability) are audited alongside it. Second, at execution time, the predictor may
optionally score candidate first edges under a per-block lookahead
(Sec.~\ref{sec:act}). In neither role is it ever composed with itself: what
the gates and the executor reject is autoregressive multi-step rollout, not
the predictor itself.

\subsection{The Retrieval Policy}
\label{sec:act}
At observation $o$ the agent retrieves the nearest abstract state with a
finite-valued plan,
\begin{equation}\label{eq:localise}
\lambda(o) \;\triangleq\; \arg\min_{u\,:\,V(u)\ \mathrm{finite}}
\ \lVert \phi(o) - c(u)\rVert,
\end{equation}
with localization residual
$\delta(o)\triangleq\lVert\phi(o)-c(\lambda(o))\rVert$, so that
$\hat V(o)\triangleq V(\lambda(o))$ is a 1-NN value-function approximator.
The agent \emph{commits} to the action blocks $a_{e_1},\dots,a_{e_H}$ of the
greedy chain $e_1=\pi(\lambda(o))$, $e_{h+1}=\pi(v(e_h))$, then
re-retrieves. Unlike retrieve-and-replay imitation, which copies one nearest
demonstration, the chain follows the globally value-optimal $\pi$ on
$\hat M_\eps$. Commitment enforces the
support constraint (only recorded actions from $\eps$-identical states
execute) and suppresses re-retrieval dithering.

An optional per-block lookahead scores candidate first edges with the frozen
predictor, one step per candidate. It is enabled only where the executor
needs single-step grounding on deep, velocity-partial chains, and where the
predictor's offline rollout-MSE ratio clears a calibrated threshold
(${\sim}0.5$). Shallow-stitching graphs never query the world model at test
time. The cost is then one value iteration per new
task, cached across all start states, and one retrieval query per replan:
no gradients, and no rollouts under the default executor.

\paragraph{What is measured where.}
Every quantity this section defines is computable offline, before any rollout. Sec.~\ref{sec:analysis} reports what these checks select on each dataset and whether their predictions hold in the closed loop. Proofs of both propositions and the full algorithm are in Appendix~A.

\section{Experiments}
\label{sec:experiments}

\begin{table*}[!t]
\centering\footnotesize
\setlength{\tabcolsep}{8pt}
\renewcommand{\arraystretch}{1.0}

\begin{tabular}{@{}l ccccc@{}}
\toprule
Method & TwoRoom & Reacher & Cube & PushT & Rollout steps \\
\midrule
\multicolumn{6}{@{}l}{\emph{World models (own planner)}} \\
DINO-WM (Zhou et al.\ 2025)            & 100 & 79 & 86 & 74 & $\sim\!10^{4}$ \\
DINO-WM $+$ prop.\ (Zhou et al.\ 2025) & 100 & -- & -- & 92 & $\sim\!10^{4}$ \\
PLDM (Sobal et al.\ 2025)              & 97  & 78 & 65 & 78 & $\sim\!10^{4}$ \\
IMWM$^{\dagger}$ (Gao et al.\ 2026)    & 99.2\,{\scriptsize$\pm$1.0} & 83.8\,{\scriptsize$\pm$5.7} & 94.2\,{\scriptsize$\pm$1.9} & 92.7\,{\scriptsize$\pm$3.4} & $\sim\!10^{4}$ \\
\midrule
\multicolumn{6}{@{}l}{\emph{CEM on frozen backbone}} \\
LeWM (Maes et al.\ 2026)   & 85.3\,{\scriptsize$\pm$2.5} & 82.7\,{\scriptsize$\pm$3.4} & 69.3\,{\scriptsize$\pm$9.8} & 89.3\,{\scriptsize$\pm$4.1} & $\sim\!10^{4}$ \\
DINO-WM/JEPA-WM (ViT-S/14) & 94.0\,{\scriptsize$\pm$2.0} & 57.3\,{\scriptsize$\pm$6.6} & 66.0\,{\scriptsize$\pm$3.3} & 11.3\,{\scriptsize$\pm$1.9} & $\sim\!10^{4}$ \\
I-JEPA (ViT-H/14)~\citep{DBLP:conf/cvpr/AssranDMBVRLB23}          & 26.7\,{\scriptsize$\pm$2.5} & 10.7\,{\scriptsize$\pm$1.9} & 52.0\,{\scriptsize$\pm$4.9} & 5.3\,{\scriptsize$\pm$0.9}  & $\sim\!10^{4}$ \\
V-JEPA 2 (ViT-L)~\citep{DBLP:journals/corr/abs-2506-09985}           & 90.0\,{\scriptsize$\pm$2.8} & 50.0\,{\scriptsize$\pm$5.9} & 60.7\,{\scriptsize$\pm$7.4} & 6.0\,{\scriptsize$\pm$1.6}  & $\sim\!10^{4}$ \\
\midrule
\multicolumn{6}{@{}l}{\emph{Goal-conditioned}} \\
GCBC (Park et al.\ 2025)  & 100 & -- & 84 & 75 & 0 \\
GCIQL (Park et al.\ 2025) & 100 & -- & 64 & 20 & 0 \\
GCIVL (Park et al.\ 2025) & 100 & -- & 56 & 33 & 0 \\
\midrule
\multicolumn{6}{@{}l}{\emph{JEPA-CTS (ours), same representation and data}} \\
\rowcolor{oursshade}
\quad on LeWM            & \textbf{99.3}\,{\scriptsize$\pm$1.2} & \textbf{100.0}\,{\scriptsize$\pm$0.0} & \textbf{97.3}\,{\scriptsize$\pm$3.1} & \textbf{94.0}\,{\scriptsize$\pm$2.0} & $\le\!1$ \\
\rowcolor{oursshade}
\quad on DINO-WM/JEPA-WM & 97.3\,{\scriptsize$\pm$1.2} & \textbf{100.0}\,{\scriptsize$\pm$0.0} & 90.7\,{\scriptsize$\pm$3.4} & 90.7\,{\scriptsize$\pm$0.9} & $\le\!1$ \\
\rowcolor{oursshade}
\quad on I-JEPA          & 88.0\,{\scriptsize$\pm$2.0} & \textbf{100.0}\,{\scriptsize$\pm$0.0} & 90.7\,{\scriptsize$\pm$4.1} & 93.3\,{\scriptsize$\pm$3.4} & $\le\!1$ \\
\rowcolor{oursshade}
\quad on V-JEPA 2        & 97.3\,{\scriptsize$\pm$1.5} & 98.0\,{\scriptsize$\pm$0.0}          & 90.0\,{\scriptsize$\pm$1.6} & 89.3\,{\scriptsize$\pm$2.5} & $\le\!1$ \\
\midrule
VAE & \multicolumn{5}{c}{\emph{rejected by offline gates (posterior collapse)}} \\
\bottomrule
\end{tabular}
\caption{\textbf{Goal-reaching success rate (\%)} on four pixel-control
  domains under the official in-trajectory protocol. JEPA-CTS (ours, shaded)
  performs zero-shot control without task-specific training. Published methods
  use their respective planners or policies. The matched CEM and JEPA-CTS rows
  share the same representation, data, and predictor, isolating the decision
  rule. Bold marks the best JEPA-CTS result in each domain. $^{\dagger}$IMWM values are quoted from the original paper, not rerun (App.~B.4).}
\label{tab:main}
\end{table*}
  \begin{table}[!t]
\centering\footnotesize
\setlength{\tabcolsep}{3.4pt}
\renewcommand{\arraystretch}{1.0}

\begin{tabular}{@{}l cc cc cc cc@{}}
\toprule
& \multicolumn{2}{c}{TwoRoom} & \multicolumn{2}{c}{Reacher}
& \multicolumn{2}{c}{Cube} & \multicolumn{2}{c}{PushT} \\
\cmidrule(lr){2-3}\cmidrule(lr){4-5}\cmidrule(lr){6-7}\cmidrule(lr){8-9}
Reward & Ours & Ref. & Ours & Ref. & Ours & Ref. & Ours & Ref. \\
\midrule
goal image       & \textbf{89} & 85.3 & \textbf{92} & 82.7 & \textbf{96} & 69.3 & \textbf{94} & 89.3 \\
programmatic     & \textbf{92} & 91.3 & \textbf{73} & 61.3 & \textbf{95} & 60.0 & \textbf{92} & 77.3 \\
dense distance   & 83 & \textbf{91.3} & 49 & \textbf{58.0} & \textbf{84} & 67.3 & \textbf{91} & 14.0 \\
labeled samples & 80 & \textbf{91.3} & 52 & \textbf{61.3} & \textbf{71} & 58.7 & \textbf{90} & 73.3 \\
\emph{random (floor)} & \multicolumn{2}{c}{27} & \multicolumn{2}{c}{10}
                      & \multicolumn{2}{c}{48} & \multicolumn{2}{c}{5} \\
\bottomrule
\end{tabular}
\caption{\textbf{Zero-shot goal-specification success rate (\%).} One reachable goal through four encodings, four
domains, 3 seeds, under the reward-interface protocol (one shared goal, 50
starts, $2\times$ budget); Ref.\ $=$ CEM.
Bold marks the winner.}
\label{tab:form}
\end{table}
\paragraph{Setup.}
Data: official LeWM checkpoints and reward-free datasets (TwoRoom, Reacher, PushT, OGBench Cube~\citep{ogbench2024}; $224^2$ pixels). The CEM baseline runs LeWM's official planner on the same frozen model (300 samples, 30 iterations). Full protocols are in App.~C, baselines and per-backbone planners in App.~B.4, and per-protocol tables and offline diagnostics in App.~D.

 \subsection{Q1: Can JEPA-CTS Replace Rollout Planning on Supported Tasks?}
\label{sec:main-results}
 Yes. Under the in-trajectory protocol, JEPA-CTS outperforms matched CEM on all four domains (Table~\ref{tab:main}); on TwoRoom, for example, success rises from $85.3\pm2.5$ to $99.3\pm1.2$, with non-overlapping pooled Wilson intervals. It also matches or exceeds the reported IMWM results across all four domains, showing that compile-then-solve can replace rollout planning on supported tasks without sacrificing performance.

\subsection{Q2: Can JEPA-CTS Transfer Across Frozen Backbones?}

  Yes. Across four frozen backbones and four domains, JEPA-CTS outperforms matched CEM in all 16 comparisons (Table~\ref{tab:main}). Each comparison uses the same representation, data, and predictor, isolating the effect of the controller. The largest gain is $89.3$ percentage points on I-JEPA/Reacher ($100.0\%$ vs.\ $10.7\%$). The VAE is rejected by the offline gates because of posterior collapse. The same gates accept a web-pretrained DINOv2 (App.~D.2).

\subsection{Q3: Can JEPA-CTS Zero-Shot Transfer Across Diverse Tasks?}
\label{sec:rewfam}
   Yes, although performance varies across tasks. We test two forms of
  zero-shot transfer: how the goal is specified and what behavior the task
  rewards. JEPA-CTS uses the same frozen model and recorded experience
  throughout, requiring no additional training for a new task.

\paragraph{Goal Specification.}
  Table~\ref{tab:form} represents the same reachable goal using a goal image,
  a programmatic reward, dense distance, or labeled samples. JEPA-CTS wins
  12 of the 16 comparisons overall. More importantly, it wins 8 of the 12
  comparisons using non-image rewards, including all four programmatic tasks.
  The four losses occur for dense or labeled rewards on TwoRoom and Reacher.

  \begin{table}[!t]
\centering\footnotesize
\setlength{\tabcolsep}{4pt}
\renewcommand{\arraystretch}{1.0}
\begin{tabular}{@{}l ccc cc@{}}
\multicolumn{6}{@{}l}{\emph{(A) Function: tasks no goal image expresses}}\\
\toprule
& \multicolumn{3}{c}{Success (\%)} & \multicolumn{2}{c}{Cost (s/ep)} \\
\cmidrule(lr){2-4}\cmidrule(lr){5-6}
Reward & Ours & CEM & rand. & Ours & CEM \\
\midrule
multi-goal            & \textbf{76.0} & 21.3 & 14.0 & \textbf{0.2} & 7.0 \\
reach-avoid           & \textbf{33.3} & 24.7 & 11.3 & \textbf{0.2} & 29.5 \\
violation ($\downarrow$) & 11.3 & \textbf{1.3} & 7.3 & & \\
loiter (occ.)         & 21.6 & \textbf{38.4} & 12.8 & \textbf{0.2} & 30.0 \\
\bottomrule
\end{tabular}

\vspace{5pt}
\begin{tabular}{@{}l ccc@{}}
\multicolumn{4}{@{}l}{\emph{(B) Trap probe: decoy nearer in latent, out of budget}}\\
\toprule
 & Success & Lured ($\downarrow$) & Chose true ($n$ decided) \\
\midrule
CEM     & 2.5           & 62.3          & 100$^\dagger$ (7/280) \\
JEPA-CTS & \textbf{45.7} & \textbf{16.7} & 99.3 (130/280) \\
\bottomrule
\end{tabular}
\\[2pt]
{\scriptsize $^\dagger$CEM leaves 97.5\% of episodes undecided.}
\caption{\textbf{Zero-shot transfer across task objectives on Wall}
  (3 seeds). Both methods share the encoder, reward labels, and predictor.
  \textbf{(A)} Performance and per-episode cost on multi-goal, reach--avoid,
  and loiter tasks. \textbf{(B)} A latent-distance trap with a 23.5-hop decoy
  under a 6-hop budget. }
\label{tab:wall}
\end{table}
\paragraph{Task Objective.}
  Table~\ref{tab:wall}~(A) tests objectives that cannot be expressed by a single
  goal image. JEPA-CTS improves multi-goal success from $21.3\%$ to $76.0\%$
  and reach-avoid success from $24.7\%$ to $33.3\%$. However, CEM produces
  fewer hazard violations ($1.3\%$ versus $11.3\%$) and higher loiter
  occupancy ($38.4\%$ versus $21.6\%$).

  \paragraph{Trap probe.}
  Table~\ref{tab:wall}~(B) tests whether the controller follows a locally closer decoy
  that lies beyond the execution budget. JEPA-CTS succeeds in $45.7\%$ of
  episodes, compared with $2.5\%$ for CEM, and reduces the lure rate from
  $62.3\%$ to $16.7\%$. Although both methods almost always choose the true
  goal when they reach an attractor, CEM does so in only $7$ of $280$
  episodes, compared with $130$ of $280$ for JEPA-CTS. The probe uses the DINO-WM representation, since on LeWM's SIGReg latent a latent-closer decoy is constructable in only $39.5\%$ of geometries versus $95\%$ for DINOv2, a partial resistance (App.~C.4).

\subsection{Q4: Can Offline Diagnostics Identify Limits?}
\label{sec:analysis}

\begin{figure*}[!t]
\centering
\includegraphics[width=0.92\textwidth]{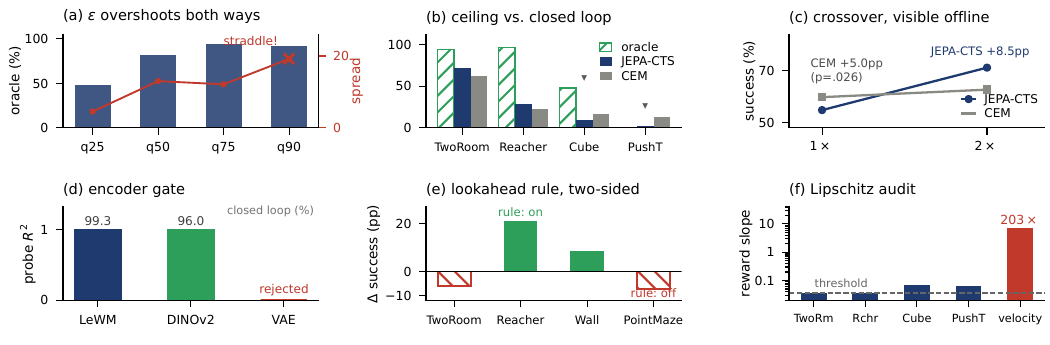}
  \caption{\textbf{Offline diagnostics of JEPA-CTS's operating boundary.}
  The panels assess merge scale, empirical reachability, execution budget,
  encoder suitability, lookahead reliability, and reward compatibility.}

\label{fig:verdict}
\end{figure*}

  \paragraph{Empirical support.}
  Yes, although the diagnostic identifies an operating boundary rather than
  predicting the exact success rate. For cross-trajectory tasks, a small
  $\eps$ provides precise state identity but permits few trajectory joins,
  whereas a large $\eps$ increases reachability at the risk of invalid merges.
  The selected $\eps$ balances directed reachability and wall-straddling
  (Fig.~\ref{fig:verdict}a), and the same setting is selected in all five
  held-out splits on TwoRoom ($5/5$ seeds, held-out reachability gap $0.00$, App.~D.4).
  The reachability oracle further separates high-support TwoRoom and Reacher
  from lower-support Cube and PushT (Fig.~\ref{fig:verdict}b). Cube's supported reachability climbs with budget ($47.5$ to $80.5\%$ from $2\times$ to $3\times$), while PushT admits no sound connected $\eps$, so its low cross-trajectory row is diagnostic, not a controller failure (App.~D.5). The oracle is not a calibrated success predictor, however, because representation and execution errors remain after a graph path has been found.
\begin{figure*}[!t]

  \centering
  \includegraphics[width=0.92\textwidth]{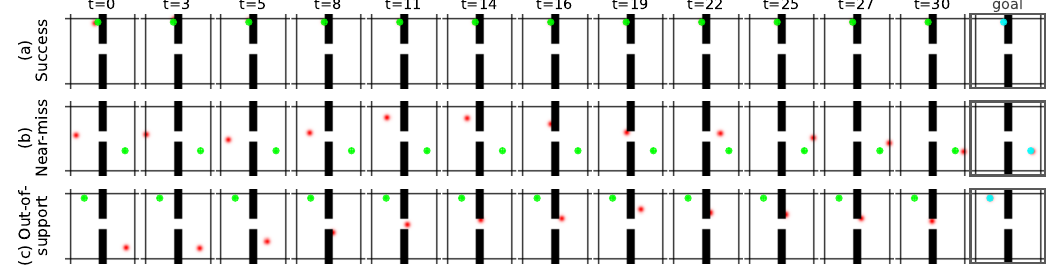}
  \caption{Typed closed-loop outcomes on Wall: (a) success; (b) near-miss at the representation-precision ceiling; (c) out-of-support drift.}
  \label{fig:outcomes}

\end{figure*}
  \paragraph{Other failure modes.}
  The remaining diagnostics test complementary prerequisites. The encoder
  gate rejects a collapsed VAE and accepts DINOv2
  (Fig.~\ref{fig:verdict}d), the executor audit determines whether
  single-step lookahead is reliable (e), and the reward audit rejects a
  velocity-based reward that exceeds its compatibility threshold by ${\sim}200\times$ (f,~App.~D.9).
  Together, these checks identify when JEPA-CTS should not be trusted; they
  provide offline warnings rather than guarantees of closed-loop success.

  \begin{table}[!t]
\centering\footnotesize
\renewcommand{\arraystretch}{1.0}
\setlength{\tabcolsep}{4pt}

\begin{tabular}{@{}l cc ccc@{}}
\toprule
 & & & \multicolumn{3}{c@{}}{CEM horizon}\\
\cmidrule(l){4-6}
Env & JEPA-CTS & Oracle & $h{=}5$ & $h{=}15$ & $h{=}25$ \\
\midrule
TwoRoom & \textbf{71.2$\pm$5.5} & 94\%    & 62.7$\pm$4.7 & 46.0$\pm$7.2 & 26.7$\pm$4.2 \\
Reacher & \textbf{29.0$\pm$2.8} & 96.5\%  & 22.8$\pm$3.9 & 8.7$\pm$5.0  & 1.3$\pm$2.3 \\
Cube    & 9.2$\pm$0.4          & 47.5\%  & \textbf{16.7$\pm$2.3} & 6.0$\pm$4.0 & 6.0$\pm$2.0 \\
PushT   & 1.5                  & $\sim$0\% & \textbf{13.3$\pm$6.1} & 0.7$\pm$1.2 & 0.7$\pm$1.2 \\
\bottomrule
\end{tabular}
\caption{\textbf{Cross-trajectory success (\%) with different planning
  horizons.} Results use 3 seeds, 200 paired tasks, and a $2\times$ execution
  budget. }
\label{tab:cross}
\end{table}

\subsection{Failure Case Study}
  \label{sec:failure}

  Table~\ref{tab:cross} shows the operating boundary at the domain level:
  JEPA-CTS leads CEM on the high-reachability TwoRoom and Reacher tasks, but
  trails it on the lower-reachability Cube and PushT tasks. The same table also isolates the horizon payoff. On TwoRoom and Reacher, CEM degrades as its planning horizon grows, while JEPA-CTS propagates value globally and stays horizon-free. For example, CEM on TwoRoom falls from $62.7$ at $h{=}5$ to $26.7$ at $h{=}25$. At the official $1\times$ budget CEM instead leads TwoRoom by $5.0$\,pp, so this cross-trajectory advantage is budget-dependent. The degradation itself is significant (McNemar $p{=}1.8{\times}10^{-6}$, App.~D.6).
  Figure~\ref{fig:outcomes} explains this gap at the episode level, showing
  successful execution, a near-miss at the representation-precision limit,
  and out-of-support drift. Together, the results show that offline
  reachability identifies weak empirical support, while representation and
  execution errors can still prevent a supported plan from succeeding.

\section{Conclusion}
By letting latent geometry decide state identity and recorded evidence alone decide connectivity, JEPA-CTS makes recorded transitions composable into a controller that is reused across tasks, beats rollout planning within support, and exposes supported reachability before execution. For JEPA-style world models this amortizes control as pretraining amortizes representation, with the predictor kept to single-step grounding rather than rollout. Running one controller on any backbone that passes the offline gates also makes a frozen encoder's fitness for control auditable in advance, attributable to the representation rather than the planner. Two directions remain: optimizing over the compiled attainable occupancy set for constrained and multi-objective control, once it can be compressed without losing supported reachability, and relaxing the recorded-support, deterministic-dynamics, and label-dependent assumptions.

\section*{Acknowledgments}
This work was supported by the Fundamental and Interdisciplinary Disciplines Breakthrough Plan of the Ministry of Education of China under Grant JYB2025XDXM116.

\bibliography{references}

\clearpage
\setcounter{secnumdepth}{2}
\counterwithin{proposition}{section}
\counterwithin{assumption}{section}
\counterwithin{table}{section}
\counterwithin{figure}{section}
\counterwithin{equation}{section}
\setcounter{algorithm}{0}
\renewcommand{\thealgorithm}{\Alph{section}.\arabic{algorithm}}
\input{appendix}

\end{document}

%% file: authors.tex
\author{
Yong Zhao\textsuperscript{1},
Wen Sun\textsuperscript{1,*},
Jianhua He\textsuperscript{2},
Yueyue Dai\textsuperscript{3},
Qubeijian Wang\textsuperscript{1}
}
\affiliations{
\textsuperscript{1}School of Cybersecurity, Northwestern Polytechnical University, Xi'an, China\\
\textsuperscript{2}School of Computer Science and Electronic Engineering, University of Essex, Colchester, U.K.\\
\textsuperscript{3}CYS, Huazhong University of Science and Technology\\
{\small fndr\_zhao@mail.nwpu.edu.cn, \{sunwen, qubeijian.wang\}@nwpu.edu.cn}\\
{\small jhe@essex.ac.uk, yueyuedai@ieee.org}\\
\textsuperscript{*}Corresponding author: Wen Sun (sunwen@nwpu.edu.cn)\\
{\small\itshape Accepted at the AAAI Conference on Artificial Intelligence (AAAI 2027).}
}

%% file: appendix.tex
\appendix

\section{Proofs and Algorithm}
\label{appendix:app:proofs}

\paragraph{Reader's guide.}
Table~\ref{appendix:tab:guide} maps the whole appendix: for each guarantee and each
experiment it gives where to look, the result that establishes it, and the
scope under which it holds. Table~\ref{appendix:tab:scope} itemizes the error sources.
The appendix runs
\S\ref{appendix:app:proofs}~proofs and algorithm,
\S\ref{appendix:app:protocol}~implementation,
\S\ref{appendix:app:env}~environments and protocols,
\S\ref{appendix:app:supp}~additional experiments (each subsection tagged by the
main-text question Q1--Q4 it supplements), and
\S\ref{appendix:app:limitations}~limitations.

\begin{table*}[!t]
\centering\footnotesize
\setlength{\tabcolsep}{5pt}
\renewcommand{\arraystretch}{1.15}

\begin{tabular}{@{}p{0.30\textwidth} c p{0.24\textwidth} p{0.30\textwidth}@{}}
\toprule
Topic / claim & Where & Result & Scope / notes \\
\midrule
\multicolumn{4}{@{}l}{\emph{Guarantees (\S\ref{appendix:app:proofs})}}\\
Compile--solve--execute procedure and its gates & \S A & Alg.~\ref{appendix:alg:npsm} & three offline tiers: representation, graph, task \\
Recorded edges never fabricate separated reachability & \S A.1 & Prop.~1 & conditional on the audited, non-straddling abstraction \\
One value-iteration solve is optimal & \S A.2 & Prop.~2 & on the compiled MDP only \\
Metric-imputed edges cannot fake a finite shortcut across a true gap & \S A.3 & Prop.~\ref{appendix:prop:leak} & $k$-NN proximity edges; diagnostic, off the main path \\
Value error within a state is bounded & \S A.4 & Assump.~\ref{appendix:ass:lip}, Prop.~\ref{appendix:prop:error} & abstraction error, not closed-loop replay \\
\addlinespace
\multicolumn{4}{@{}l}{\emph{Setup and reproducibility (\S\ref{appendix:app:protocol}, \S\ref{appendix:app:env})}}\\
Datasets and frozen backbone & \S B.1 & frozen encoder & offline; no environment interaction \\
Graph construction and hyperparameters & \S B.2 & Tables~\ref{appendix:tab:hparams},~\ref{appendix:tab:graphstats} & one offline rule per knob \\
Compute, timing, statistics & \S B.3 & single-GPU; $n{=}3$ seeds & wall-clock and paired reads \\
Baselines and parity & \S B.4 & Table~\ref{appendix:tab:baselines} & matched renderer and seeds \\
Environments, reward families, protocols & \S C & Table~\ref{appendix:tab:rewdefs} & frozen offline datasets \\
\addlinespace
\multicolumn{4}{@{}l}{\emph{Evidence (\S\ref{appendix:app:supp}), by main-text question}}\\
Q1 replacing rollout planning: the per-task value-iteration solve converges & \S D & Table~\ref{appendix:tab:viconv} & fixed-point residual and hop counts \\
Q2 transfer across frozen backbones & \S D & Tables~\ref{appendix:tab:plug},~\ref{appendix:tab:encoders} & node-level rewards within recorded support \\
Q3 zero-shot transfer across diverse tasks & \S D & Table~\ref{appendix:tab:rewfam} & feasibility screened by the $V_H$ gate \\
Q4 offline diagnostics identify the limits & \S D & Tables~\ref{appendix:tab:radius},~\ref{appendix:tab:oracle},~\ref{appendix:tab:eps},~\ref{appendix:tab:executor},~\ref{appendix:tab:leak},~\ref{appendix:tab:lipschitz} & audits need benchmark position labels \\
\bottomrule
\end{tabular}
\caption{Reader's guide to the appendix: every guarantee and experiment, where
to find it, the result that establishes it, and its scope. Table numbers
resolve to Sec.~\ref{appendix:app:proofs}--\ref{appendix:app:limitations}; Q1--Q4 are the
main-text questions.}
\label{appendix:tab:guide}
\end{table*}

\begin{algorithm}[!t]
\caption{JEPA-CTS}
\label{appendix:alg:npsm}
\begin{algorithmic}[1]
\REQUIRE frozen triple $(\phi,\mathrm{pred},\mathcal{D})$ passing the offline
gates; quantile $q$; discount $\gamma$; horizon $H$ (graph steps); VI tolerance
$\mathrm{tol}$
\STATE \textbf{Compile (once, offline, no gradients):}
\STATE \quad encode all frames $z_i\leftarrow\phi(o_i)$
\STATE \quad $\eps\leftarrow\eps_q$, the $q$-quantile of cross-trajectory
1-NN distances (Eq.~(2)), $q$ chosen by the offline rule
\STATE \quad build $\mathcal{G}_\eps$ ($\eps$-NN graph on frames);
$\mathcal{N}\leftarrow$ connected components, with map $\nu$ and centroids
$c(u)$
\STATE \quad $\mathcal{E}\leftarrow$ recorded $\kappa$-transitions with their
action blocks (Eq.~(3)); give every node with $A(u)=\varnothing$ a zero-reward
self-loop (sink)
\STATE \quad run offline gates in three tiers:
\emph{representation} (probe $R^2$, 1-NN scale, per-edge predictor audit,
Eq.~(7)) $\to$ \textbf{reject the backbone};
\emph{graph} (merge spread, wall-straddle count, oracle reach) $\to$
\textbf{declare this graph / task distribution unsupported};
\emph{task} gates ($V_H$, reward Lipschitz, qvel spread) applied per task in
Solve $\to$ \textbf{decline the task}
\STATE \textbf{Solve (per task, no learning):}
\STATE \quad $\hat r\leftarrow$ node reward from the task specification
(Eq.~(6)); goal-image rewards make goal nodes absorbing (per-task terminal
mask; $\mathcal{E}$ unchanged)
\STATE \quad $V\leftarrow0$; sparse value iteration (Eq.~(5)) until
$\lVert V_{k+1}-V_k\rVert_\infty\le\mathrm{tol}$ or $2000$ sweeps;
$\pi(u)\leftarrow$ argmax edge; record $V_H$ (value truncated at $H$ sweeps)
\STATE \quad \textbf{if} $\hat r\ge0$ is sparse \textbf{and}
$V_H(\lambda(o_0))\le\tau_{\mathrm{feas}}{=}10^{-9}$ \textbf{then return}
\emph{decline} (no recorded path collects reward within budget); for rewards
with negative terms (reach--avoid) gate instead on goal reachability
$\mathrm{Reach}_H(\lambda(o_0),\mathcal{G}_{\mathrm{goal}})$
\STATE \textbf{Act (closed loop, retrieval only):}
\WHILE{episode not done}
\STATE $u\leftarrow\lambda(o)=\arg\min_{u\in\mathcal{N}}
\lVert\phi(o)-c(u)\rVert$ (Eq.~(8)); log snap distance $\delta(o)$
(feasibility gated separately by $\delta(o)$ and $V_H$; in practice the nearest
of $k{=}10$ candidates with a planned out-edge)
\STATE build the greedy chain $e_1{=}\pi(u)$, $e_{h+1}{=}\pi(v(e_h))$,
$h<H$; \textbf{if} the offline rollout-MSE ratio licensed lookahead
(${\lesssim}0.5$), rescore candidate first edges with one predictor step
\STATE commit: execute the $H$ action blocks $a_{e_1},\dots,a_{e_H}$, then
re-retrieve
\ENDWHILE
\end{algorithmic}
\end{algorithm}

\paragraph{Conventions.}
Throughout, $\hat M_\eps$ is the empirical MDP of the main paper
(Definition~1) with edge set $\mathcal{E}$, out-edges $A(u)$, recorded
endpoint $v(e)$, and per-edge reward $\bar r(e)\triangleq\hat r(v(e))$
(reward on arrival). We assume deterministic latent dynamics, as holds in
the benchmark suites used, so a recorded transition is the true outcome of
its action block. A node with $A(u)=\varnothing$ is given a single self-loop
with $\bar r=0$ (equivalently, it transitions to a zero-reward absorbing
sink), matching the implementation's $V(u)=0$. Absorbing goal nodes for the
goal-image interface pay $\bar r$ once and then enter the sink; this is the
standard terminal-state modification and does not affect the arguments below.
It is a reward-specific terminal mask applied by the solver at solve time, and
the recorded base graph $(\mathcal{N},\mathcal{E})$ is never rebuilt: no recorded
transition is added or removed.
Under these conventions every node has at least one action, the behavior
policy is feasible, and total occupancy mass is finite, so the empirical
occupancy-measure program~\eqref{appendix:eq:emp-lp} is a feasible, bounded, finite
linear program. Algorithm~\ref{appendix:alg:npsm} summarizes the full pipeline: an
offline compile pass, one value iteration per task, and a closed-loop retrieval
policy.

\subsection{Proof of Proposition~1 (Faithfulness)}

Consider any directed path in $\hat M_\eps$ whose first node contains an
$A$-frame; we induct on path length to show that every node on it has all of
its members in $\mathrm{Reach}^*(A)$.
\emph{Base:} the first node has an $A$-frame and $A\subseteq\mathrm{Reach}^*(A)$;
since the merge respects the separation, its members are all inside or all
outside $\mathrm{Reach}^*(A)$, and one is inside, so all are.
\emph{Step:} if $u$ has all members in $\mathrm{Reach}^*(A)$ and $u\!\to\!w$ is
an edge, then by the edge construction (Eq.~(3)) it is a recorded transition
$i\to i{+}\kappa$ with $\nu(i)=u$, $\nu(i{+}\kappa)=w$; hence
$z_i\in u\subseteq\mathrm{Reach}^*(A)$, and a true $\kappa$-step gives
$z_{i+\kappa}\in\mathrm{Reach}^*(A)$, so $w$ has an inside member and, by the
respect condition, all inside. Thus every node reachable from the start lies
in $\mathrm{Reach}^*(A)$; since $B\cap\mathrm{Reach}^*(A)=\varnothing$, no
$B$-node is reachable. For a reward supported on $B$, every node in the forward
closure of $A$ has $\hat r=0$, so value iteration returns $\hat V\equiv0$
there. \hfill$\square$

\noindent\emph{Remark.} The hypothesis (the merge respects the separation) is
discharged by the wall-straddle audit, which needs benchmark position labels;
the guarantee is thus conditional on an audited, non-straddling abstraction
(Table~\ref{appendix:tab:scope}).

\subsection{Proof of Proposition~2 (Optimality)}

Restricted to $\hat M_\eps$, the occupancy-measure problem is the finite LP
over recorded-edge flows
\begin{equation}\label{appendix:eq:polytope}
\begin{aligned}
\widehat{\mathcal{D}}_\eps \triangleq \Bigl\{\, d\in\R_{\ge0}^{\mathcal{E}}
:\ &\textstyle\sum_{e\in A(u)} d(e) \;=\; (1{-}\gamma)\,\hat\mu(u)\\
&+\, \gamma \textstyle\sum_{e:\,v(e)=u} d(e)
\quad\forall u\in\mathcal{N} \Bigr\},
\end{aligned}
\end{equation}
with $\hat\mu$ the empirical initial distribution, and for a node reward
$\hat r$ the zero-shot problem reads
\begin{equation}\label{appendix:eq:emp-lp}
\max_{d\in\widehat{\mathcal{D}}_\eps}\
\textstyle\sum_{e\in\mathcal{E}} d(e)\,\hat r(v(e)).
\end{equation}

\emph{Step 1 (the polytope is the set of realizable occupancies).}
For a stationary policy $\pi$ started from $\hat\mu$, set
$d^\pi(e)\triangleq(1-\gamma)\sum_{t\ge0}\gamma^t\,
\Pr_{\hat\mu,\pi}[\,e_t=e\,]$; summing over $e\in A(u)$ and splitting the
$t{=}0$ term yields the flow constraint of~\eqref{appendix:eq:polytope}, so
$d^\pi\in\widehat{\mathcal{D}}_\eps$. Conversely, $\pi_d(e\,|\,u)\propto d(e)$
(arbitrary off the positive-out-mass nodes) satisfies $d^{\pi_d}=d$ by the
standard occupancy induction (\citealp{puterman1994}, Thm.~6.9.1;
\citealp{psm2024}). Hence $\widehat{\mathcal{D}}_\eps=\{d^\pi:\pi\
\text{stationary}\}$ is exactly the set of realizable occupancies.

\emph{Step 2 (LP duality and value iteration).}
Dualizing~\eqref{appendix:eq:emp-lp} with one multiplier $V(u)$ per flow constraint
yields
\[
\begin{aligned}
\min_{V}\ &(1-\gamma)\,\hat\mu^{\!\top}V\\
\text{s.t.}\quad &V(u)\ge\bar r(e)+\gamma V(v(e))
\quad\forall u,\ e\in A(u).
\end{aligned}
\]
The Bellman operator
$(\mathcal{T}V)(u)=\max_{e\in A(u)}[\bar r(e)+\gamma V(v(e))]$ is a
$\gamma$-contraction, so value iteration converges to the unique $V^\star$,
dual-feasible and tight at the argmax edges. Let $\pi^\star$ select one argmax
edge per node and $d^\star\triangleq d^{\pi^\star}$ (primal-feasible by
Step~1). Since $d^\star$ charges only argmax edges, where the dual is tight,
complementary slackness holds; by finite-LP strong duality $d^\star,V^\star$
are jointly optimal, with
$\max_{d}\langle d,\bar r\rangle=(1-\gamma)\hat\mu^{\!\top}V^\star$, so the
value-iteration fixed point solves~\eqref{appendix:eq:emp-lp}.

\emph{Step 3 (vertex form).}
Let $d=d^\pi$ for deterministic $\pi$ and $d=\tfrac12(d_1+d_2)$ with
$d_i\in\widehat{\mathcal{D}}_\eps$. On the support of $d$ each node has
out-mass on a single edge, and $d_i\le2d$ forces both $d_i$ onto those same
edges; their policies then agree with $\pi$ on its reachable set, which fixes
the occupancy, so $d_1=d_2=d$ and deterministic occupancies are extreme
points. Conversely, a vertex is a basic feasible solution of~\eqref{appendix:eq:polytope}, and
by the standard correspondence between basic feasible solutions and
deterministic policies (\citealp{puterman1994}, Thm.~6.9.1) it places out-mass
on a single edge per live node, i.e., the occupancy of a deterministic policy. So the vertices are exactly
these occupancies, and $d^\star$ is a vertex of the PSM polytope in the sense
of \citet{psm2024}. \hfill$\square$

\subsection{Metric-Imputed Edges Leak Value}

The following makes precise the claim in the main paper that admitting edges
by latent proximity, rather than by recorded evidence, can overestimate value
across a barrier.

\begin{proposition}[Metric-imputed edges leak value]\label{appendix:prop:leak}
Augment $\mathcal{E}$ with \emph{proximity edges}: for each frame $z_i$, an
edge $\nu(z_i)\!\to\!\nu(z_j)$ for every $z_j$ among the $k$ nearest latent
neighbors of $z_i$ with $\nu(z_j)\neq\nu(z_i)$ (a construction JEPA-CTS does
\emph{not} perform; cf.\ Eq.~(3)). Since distinct nodes contain no
$\eps$-close pair, every such imputed edge spans a latent distance
exceeding $\eps$. Suppose the metric aliases across the barrier at this
imputation scale: some $a\in A$, $b\in B$ lie in distinct abstract states
with $b$ among the $k$ nearest neighbors of $a$, and the far side is covered:
the recorded data attains the optimal $B$-value $R_B$ from $b$,
$\hat V(\nu(b))\ge R_B$. Then $\hat V'(\nu(a))\ge\gamma R_B$, and:
\begin{itemize}
\item[(i)] \emph{Finite shortcut.} If the true dynamics need
$\Delta<\infty$ $\kappa$-steps from $a$ to reach $B$, then
$V^*(a)\le\gamma^{\Delta}R_B$, so the imputed graph overestimates value by at
least $R_B(\gamma-\gamma^{\Delta})$, growing with the shortcut depth $\Delta$.
\item[(ii)] \emph{Unreachable.} If $B$ is unreachable from $a$ under the true
dynamics, then $V^*(a)=0$ while $\hat V'(\nu(a))\ge\gamma R_B$: the absolute
error is at least $\gamma R_B$, and no finite multiplicative approximation
ratio exists.
\end{itemize}
The offending edges are exactly the cross-barrier proximity imputations.
\end{proposition}

\noindent\emph{Proof.}\
Since $b$ is among the $k$ nearest neighbors of $a$ and $\nu(a)\neq\nu(b)$, the
augmentation adds the edge $\nu(a)\!\to\!\nu(b)$; following it and then the
recorded $B$-side data, with nonnegative arrival rewards, yields
$\hat V'(\nu(a))\ge\gamma\hat V(\nu(b))\ge\gamma R_B$. For (i), under the true
dynamics every route from $a$ to the rewarded set needs at least $\Delta$
$\kappa$-steps and ends at value $\le R_B$, so $V^*(a)\le\gamma^{\Delta}R_B$;
subtracting gives a gap of at least $R_B(\gamma-\gamma^{\Delta})\ge0$. For (ii),
no route exists, so $V^*(a)=0$ and the absolute gap is at least $\gamma R_B$;
since the true value is zero, no multiplicative guarantee of the form
$\hat V'\le C\,V^*$ can hold for any finite $C$. The responsible edge is a
cross-barrier proximity imputation.
\hfill$\square$

\subsection{Value Error Within a State}
\label{appendix:app:valueerror}

Faithfulness (Proposition~1) controls topology, and the residual error is
aliasing inside an abstract state, set by the realized merge radius
$\rho_\eps \triangleq \max_{u}\max_{i:\,\nu(i)=u}\lVert z_i-c(u)\rVert$ (a latent
quantity, $\rho_\eps\le\eps$ absent chaining). The main paper's ``spread'' is its
position-space counterpart, which the position probe ($R^2\!\approx\!1$) ties
linearly to the latent metric.

\begin{assumption}\label{appendix:ass:lip}
On the support of $\mathcal{D}$ and a latent neighborhood of it, the reward is
$L_r$-Lipschitz and the optimal value $L_V$-Lipschitz in the latent metric
(validated empirically in Table~\ref{appendix:tab:lipschitz}).
\end{assumption}

\begin{proposition}[Value error]\label{appendix:prop:error}
Under Assumption~\ref{appendix:ass:lip}, for any dataset state $s$,
\[
\bigl|\hat V(\nu(s)) - V^*(s)\bigr|
\;\le\; \frac{(L_r+2L_V)\,\rho_\eps}{1-\gamma} \;+\; C_{\mathrm{cov}}(s),
\]
where $C_{\mathrm{cov}}(s)\ge0$ is the coverage deficit, at most
$\theta+L_V\eps$ whenever the dataset records a $\theta$-optimal trajectory
starting within $\eps$ of $s$. A test observation adds one further term, stated
after the proof.
\end{proposition}

\noindent\emph{Proof.}\
Recall $\rho_\eps=\max_u\max_{i:\nu(i)=u}\lVert z_i-c(u)\rVert$ and
$\hat r(u)=r(c(u))$; $V^*$ denotes the optimal value of the underlying latent
MDP in the same arrival-reward convention, one decision per $\kappa$
environment steps. By the edge construction (Eq.~(3)) and the definition of
$\rho_\eps$, edges and recorded $\kappa$-transitions correspond both ways: every
$e\in A(u)$ has dataset frames $i,j{=}i{+}\kappa$ on one trajectory with
$\nu(i)=u$, $\nu(j)=v(e)$, $a_e=a_{i:i+\kappa}$, and both
$\lVert z_i-c(u)\rVert,\lVert z_j-c(v(e))\rVert\le\rho_\eps$; conversely, every
recorded $\kappa$-block of a trajectory is such an edge.

\emph{Aliasing (upper) direction.}
Let $D\triangleq\sup_{u}\sup_{s:\,\nu(s)=u}[\hat V(u)-V^*(s)]$, finite since
rewards are bounded on the support. Fix $s$ with $\nu(s)=u$ and let $e^\star$
attain $\hat V(u)=\bar r(e^\star)+\gamma\hat V(v(e^\star))$ (self-loop nodes
give $\hat V(u)=0\le V^*(s)+D$ when $D\ge0$). Ground $e^\star$ at
$(z_i\to z_j)$ by the correspondence above. Then
$\bar r(e^\star)=r(c(v(e^\star)))\le r(z_j)+L_r\rho_\eps$ and
$\hat V(v(e^\star))\le V^*(z_j)+D$. As $a_{e^\star}$ was executed at $z_i$ in
the data it is admissible there, so
$r(z_j)+\gamma V^*(z_j)=Q^*(z_i,a_{e^\star})\le V^*(z_i)$; and
$\lVert z_i-\phi(s)\rVert\le2\rho_\eps$ via the centroid gives
$V^*(z_i)\le V^*(s)+2L_V\rho_\eps$. Chaining these,
$\hat V(u)\le V^*(s)+(L_r+2L_V)\rho_\eps+\gamma D$, so taking the supremum
$D\le(L_r+2L_V)\rho_\eps+\gamma D$, i.e.,
$D\le(L_r+2L_V)\rho_\eps/(1-\gamma)$.

\emph{Coverage (lower) direction.}
Suppose the dataset records a trajectory $(z'_0,z'_\kappa,\dots)$ with
$\lVert z'_0-\phi(s)\rVert\le\eps$ whose graph-step return
$R\triangleq\sum_{k\ge0}\gamma^k r(z'_{(k+1)\kappa})$ is $\theta$-optimal,
$R\ge V^*(z'_0)-\theta$. The $\eps$-identity construction makes $z'_0$ and
$\phi(s)$ $\eps$-adjacent, so $\nu(z'_0)=\nu(s)$; the trajectory's
$\kappa$-blocks are edges by the correspondence above, so following them is
feasible and
\[
\begin{aligned}
\hat V(\nu(s))
&\ge\sum_{k\ge0}\gamma^k\,r\bigl(c(\nu(z'_{(k+1)\kappa}))\bigr)\\
&\ge R-\frac{L_r\rho_\eps}{1-\gamma}.
\end{aligned}
\]
With $V^*(s)\le V^*(z'_0)+L_V\eps$ this gives
$V^*(s)-\hat V(\nu(s))\le\theta+L_V\eps+L_r\rho_\eps/(1-\gamma)$. Setting
$C_{\mathrm{cov}}(s)$ to the best such deficit over recorded trajectories
($+\infty$ if none reaches the node), the two directions combine into
\[
\begin{aligned}
\bigl|\hat V(\nu(s))-V^*(s)\bigr|
&\le\frac{(L_r+2L_V)\rho_\eps}{1-\gamma}+C_{\mathrm{cov}}(s),\\
C_{\mathrm{cov}}&\le\theta+L_V\eps,
\end{aligned}
\]
proving the proposition. \hfill$\square$

\emph{Scope.} Proposition~\ref{appendix:prop:error} bounds abstraction error at the
recorded source $z_i$, not the closed-loop error of replaying $a_e$ from a
different merged member $s$ (which would need a Lipschitz bound on
$\lVert T(s,a_e)-T(z_i,a_e)\rVert$). Execution error is kept separate and audited
empirically (Table~\ref{appendix:tab:scope}).

\begin{table}[!t]
\centering\footnotesize
\setlength{\tabcolsep}{3pt}

\begin{tabular}{@{}p{0.34\columnwidth}p{0.26\columnwidth}p{0.30\columnwidth}@{}}
\toprule
Error source & Theory & Empirical audit \\
\midrule
fabricated recorded edge & none exist (Eq.~(3)) & per-edge predictor gate (Eq.~(7)) \\
merge across a separation & Prop.~1 hypothesis & wall-straddle count (needs position labels) \\
within-node aliasing & Prop.~\ref{appendix:prop:error}: $O(\rho_\eps)$ & merge spread; Table~\ref{appendix:tab:lipschitz} \\
replay from another member & no closed-form bound & predictor gate; Table~\ref{appendix:tab:executor} \\
out-of-support task & $C_{\mathrm{cov}}$ diverges & $V_H$ gate; oracle (Table~\ref{appendix:tab:oracle}) \\
stochastic transitions & assumed away & deterministic suites only \\
\bottomrule
\end{tabular}
\caption{Error sources and where each is controlled.}
\label{appendix:tab:scope}
\end{table}

\emph{Retrieval (test observations).}\
The object deployed at test time is $\hat V(o)\triangleq V(\lambda(o))$, the
value of the retrieved node. For $z=\phi(o)$, pick a member frame $z_i$ of
$u=\lambda(o)$; by the triangle inequality, Proposition~\ref{appendix:prop:error} at
$z_i$, and $L_V$-Lipschitzness over $\lVert z_i-z\rVert\le\rho_\eps+\delta(o)$,
\[
\bigl|\hat V(o)-V^*(z)\bigr|
\;\le\;\frac{(L_r+2L_V)\rho_\eps}{1-\gamma}+C_{\mathrm{cov}}
+ L_V\bigl(\rho_\eps+\delta(o)\bigr),
\]
where the snap distance $\delta(o)$ is self-flagging at test time. With $k$-NN
label spreading the reward $\hat r(u)$ becomes a convex combination of nearby
sample labels, adding a smoothing term of the same Lipschitz form.

\section{Implementation Details}
\label{appendix:app:protocol}

We report the main settings behind every number in the main paper. A curated core
implementation (compile, solve, act, and the offline gates), per-environment
configuration files, and the experiment ledger accompany the submission; the full
pipeline and diagnostic scripts will be released publicly upon publication.

\subsection{Datasets and model}

All four domains use the official LeWM reward-free offline datasets of
$224{\times}224$ RGB observations with actions: $0.92$M frames on TwoRoom,
$2.01$M on Reacher and Cube, and $2.34$M on PushT (${\sim}10$K--$18.7$K
episodes), with $10$-D action blocks ($25$-D on Cube). No data is collected or
relabeled at training time, and rewards enter only at test time. We use the
public LeWM checkpoints unchanged: a ViT-tiny (patch~14, $224^2$ input,
ImageNet normalization) whose CLS token is projected to a $d{=}192$ latent,
trained with the SSL objective Eq.~(1) of the main paper. One model step spans
$\kappa{=}5$ environment steps and consumes the action block $a_{t:t+\kappa}$
flattened time-major. The encoder and its action-conditioned predictor are
frozen throughout; the predictor is queried only by the optional lookahead
executor.

\subsection{Graph construction and hyperparameters}

$\eps$ is the $q$-quantile of cross-trajectory $1$-NN latent distances
(Eq.~(2)). The quantile is not hardcoded but set by a two-stage offline rule:
(i)~select the smallest $q$ with oracle reach ${\ge}90\%$ and zero straddles,
once per task distribution; (ii)~if no $q$ satisfies both criteria, the task
distribution is declared \emph{unsupported} and declined. In-trajectory the rule
selects q25 on all four domains; cross-trajectory it selects q75 on TwoRoom and
Reacher and declares Cube and PushT unsupported (Table~\ref{appendix:tab:oracle}: no
audited-sound graph reaches $90\%$). The cross-trajectory Cube and PushT rows of
Table~4 are therefore \emph{diagnostic only}: they run the soundest audited
graph in each case (Cube q25, PushT q50; Table~\ref{appendix:tab:oracle}) and are not outputs of a
passed compilation. Nearest neighbors use exact \texttt{faiss}
(IndexFlatL2) below $10^5$ latents and an IVF index trained on a $10^5$
subsample above it. Abstract states are connected components of the $\eps$-NN
graph, and edges are the recorded $\kappa$-transitions with their action
blocks (Eq.~(3)); Table~\ref{appendix:tab:graphstats} lists the resulting sizes. The
per-edge predictor audit (Eq.~(7)) is computed once over every recorded edge in
the same offline pass as the other gates, comparing the frozen predictor's
one-step forecast from each edge's source centroid against its recorded
successor centroid, before any closed-loop rollout. Table~\ref{appendix:tab:hparams}
collects all hyperparameters. Before any other offline gate runs, a consistency
smoke check re-encodes a sampled dataset frame through the evaluation-time
preprocessing and compares it by L2 to its stored latent, and passing runs land
in a $0.10$--$0.26$ distance-ratio band (it caught a $197\times$ normalization
mismatch on the I-JEPA backbone).

\begin{table}[!t]
\centering\footnotesize
\setlength{\tabcolsep}{5pt}

\begin{tabular}{@{}l >{\raggedright\arraybackslash}p{0.46\columnwidth}@{}}
\toprule
Setting & Value \\
\midrule
Model step $\kappa$              & $5$ \\
Latent dimension $d$             & $192$ \\
Discount $\gamma$                & $0.97$ (TwoRoom), \\
                                 & $0.95$ (Reacher, Cube, PushT) \\
Merge radius $\eps$              & offline rule: q25 (in-traj.); cross-traj.\ q75 or \emph{unsupported} (Sec.~B.2) \\
Retrieval $k$-NN candidates      & $10$ \\
Value iteration                  & tol.\ $10^{-6}$, ${\le}2000$ sweeps \\
CEM baseline                     & $300$ samples $\times$ $30$ iterations \\
Evaluation                       & $50$ tasks/seed, seeds $42/43/44$ \\
Budget                           & $50$ environment steps \\
$\mathrm{PlanConfig}$            & horizon $5$, receding $5$, block $5$ \\
Goal offset (in-traj.)           & $25$ steps \\
\bottomrule
\end{tabular}
\caption{Hyperparameters. Values are shared across domains unless noted.}
\label{appendix:tab:hparams}
\end{table}

\begin{table}[!t]
\centering\footnotesize
\setlength{\tabcolsep}{4pt}

\begin{tabular}{@{}l r c cc c@{}}
\toprule
Domain & nodes & out-deg. & encode & merge & size \\
\midrule
TwoRoom & $725$k\,/\,$377$k & $1.2$/$2.3$ & $36$\,m & $2.1$\,m & $0.28$\,GB \\
Reacher & $1.74$M & $1.1$ & $81$\,m & $6.9$\,m & $0.69$\,GB \\
Cube    & $1.08$M & $1.8$ & $107$\,m & $7.5$\,m & $0.82$\,GB \\
PushT$^{*}$ & $1.78$M & $1.3$ & $150$\,m & $9.3$\,m & $1.30$\,GB \\
\bottomrule
\end{tabular}
\caption{Compiled graph: size and one-off build cost (single RTX~5090).
$^{*}$PushT is unstitchable across trajectories (Table~\ref{appendix:tab:oracle}). The
row reports its in-trajectory (q25) graph ($2.34$M frames $\to$ $1.78$M nodes,
$2.24$M edges), which backs the in-trajectory PushT result of Table~1.}
\label{appendix:tab:graphstats}
\end{table}

\subsection{Compute, timing, and statistics}

Encoding and the CEM baseline run on a single RTX~5090 (TwoRoom encoding
${\sim}36$\,min at ${\sim}420$\,fps); graph construction and JEPA-CTS inference
run on CPU. DM-Control rendering uses \texttt{dm\_control}~$1.0.39$ with
\texttt{mujoco}~$3.9.0$ under a software rasterizer
(\texttt{MUJOCO\_GL=osmesa}) because the container's hardware EGL is unavailable.
This is the source of the Reacher rendering gap noted below.

On the LeWM domains JEPA-CTS spends $76$--$115$\,s end to end for $50$ tasks
(one value iteration per new task, a few hundred sparse passes cached
thereafter, plus one $k$-NN retrieval per replan), against CEM's $48$--$95$\,s
at $9{,}000$ rollouts per replan with nothing cached across goals. JEPA-CTS's
cost is one-off per task and amortized over every start state and replan while
CEM pays it again at each decision. The per-decision ratio (${\sim}100\times$ on
the released stack) and the end-to-end totals therefore measure different costs. The
compile is one-off ($38$--$159$\,min per domain, encode $+$ merge in
Table~\ref{appendix:tab:graphstats}), after which each task costs one cached value
iteration and each replan one $k$-NN query, so it amortizes after
$N^\star=T_{\mathrm{compile}}/(t_{\mathrm{CEM}}-t_{\mathrm{CTS}})$ tasks. At the
jepa-wms per-episode costs (${\sim}1.2$ vs.\ ${\sim}100$--$160$\,s), even the
largest LeWM-scale compile ($159$\,min) would amortize within ${\sim}60$--$100$
episodes. On the LeWM domains, where GPU CEM's end-to-end totals are comparable
to JEPA-CTS's CPU totals at the $50$-task scale, the case instead rests on the
${\sim}100\times$ per-decision ratio and reuse across goals and replans rather
than on wall-clock at small task counts.

Official-protocol cells are mean$\pm$std over the $3$ seeds, and the separation
claims use pooled Wilson $95\%$ intervals ($n{=}150$). Cross-trajectory
comparisons are paired (identical task pairs across methods), reported with
exact McNemar tests and $95\%$ intervals on the paired success difference. Cells
reported without a $\pm$ are single runs ($n{=}1$), except where quoted from prior work.

\subsection{Baselines}
Table~\ref{appendix:tab:baselines} summarizes parity. Two details are not in the table. On
Reacher the software rasterizer reproduces LeWM-CEM at $76.7$ (osmesa) vs.\
$86.0$ reported under hardware rendering, with our EGL run at $82.7$ in between.
The gap appears only on Reacher and is absent for JEPA-CTS, which reads dataset
pixels and scores $100$ under both renderers. The Form-axis CEM cost is
$\min_{z^+}\lVert\hat z-z^+\rVert$ to the nearest labeled-positive latent
(softmax-kernel aggregate, $T{=}1$, for dense distance), evaluated at the
candidate's \emph{terminal} predicted latent (cumulative only for loiter), over
the same $10^4$-frame label set as JEPA-CTS.

\begin{table}[!t]
\centering\footnotesize
\setlength{\tabcolsep}{2.5pt}

\begin{tabular}{@{}p{0.15\columnwidth}p{0.15\columnwidth}p{0.18\columnwidth}p{0.13\columnwidth}p{0.06\columnwidth}p{0.18\columnwidth}@{}}
\toprule
Baseline & Encoder & Dynamics & Reward & Rerun & Notes \\
\midrule
LeWM-CEM & frozen LeWM & official predictor rollout & goal image & yes & Reacher render gap (text) \\
Alt.-CEM & frozen DINO-WM / I-JEPA / V-JEPA~2 & shared MLP predictor, passes Eq.~(7) & goal image & yes & same recipe for all three \\
Form-CEM & frozen LeWM & official predictor & identical labels as ours & yes & terminal-latent cost (text) \\
IMWM~\citep{gao2026imwm} & own & own & goal image & no & quoted; calibration point \\
DINO-WM / PLDM / GC$^*$ & own & own & own & no & quoted from papers \\
\bottomrule
\end{tabular}
\caption{Baseline parity. All rerun cells: $3$ seeds, our hardware.}
\label{appendix:tab:baselines}
\end{table}

\paragraph{Encoder-ablation encoders.}
The encoder ablation swaps $\phi$ for a frozen web-pretrained DINOv2-small
(CLS, $384$-D) and for a VAE trained to the recipe of \citet{zswm2025}
($64^2$ input, $50$ epochs, batch $128$, sum-form KL annealed
$0\!\to\!10^{-3}$), with the graph pipeline otherwise identical
(Table~\ref{appendix:tab:encoders}). DINOv2 passes every gate and achieves comparable
single-seed closed-loop performance ($96.0$ vs.\ $99.3{\pm}1.2$). The VAE
posterior-collapses and is rejected at the first gate.

\section{Environment and Task Details}
\label{appendix:app:env}

\subsection{Goal-reaching protocols}

\paragraph{In-trajectory (official) protocol.}
Following LeWM: $50$ tasks per seed, with start and goal injected from dataset
episodes at a $25$-step goal offset and success judged by the environment.
Actions are planned in the dataset-fitted standardized action space and
de-standardized before execution. In-trajectory graphs use the precision
setting $\eps_{\mathrm{q25}}$.

\paragraph{Cross-trajectory protocol.}
Start and goal are drawn from \emph{different} trajectories; the same $n{=}200$
pairs are evaluated by every method over $3$ seeds ($600$ paired tasks). The
$1\times$/$2\times$ budgets are the official budget and twice it. On Reacher
the executor follows the offline rule (per-block predictor lookahead); on
TwoRoom it commits. Cross-trajectory graphs use $\eps_{\mathrm{q75}}$.

\subsection{Reward families}

We probe the reward interface with the families of Table~\ref{appendix:tab:rewdefs},
spanning reach--avoid, multi-goal, stay-region, angle-target, velocity-calm, and
distance-shaping objectives. Each labels a fixed set of sampled frames with a
ground-truth reward and spreads it to graph nodes by inverse-distance $k$-NN
before a single fixed-reward value iteration. Table~\ref{appendix:tab:rewdefs} defines
the families.

\begin{table*}[!t]
\centering\footnotesize

\begin{tabular}{@{}lll@{}}
\toprule
Family & Reward & Key parameters \\
\midrule
\multicolumn{3}{@{}l}{\emph{TwoRoom (position $p$)}} \\
reach--avoid & $\mathbf{1}\{\lVert p-B\rVert{<}15\}-0.5\,\mathbf{1}\{\lVert p-H\rVert{<}25\}$ & $B{=}(160,150)$, $H{=}(60,150)$ \\
multi-goal   & $0.7\,\mathbf{1}\{\lVert p-A\rVert{<}15\}+0.3\,\mathbf{1}\{\lVert p-B\rVert{<}15\}$ & $A{=}(60,60)$ \\
stay-region  & $\mathbf{1}\{p\in R\}$ & $R{=}[140,190]{\times}[40,90]$ \\
\addlinespace
\multicolumn{3}{@{}l}{\emph{Reacher (joint state $q,\dot q$)}} \\
angle-target   & $\mathbf{1}\{\lVert q\ominus Q_1\rVert{<}0.25\}$ & $Q_1{=}(-0.6,0.8)$ \\
velocity-calm  & $\mathbf{1}\{\lVert\dot q\rVert{<}0.8\}$ & velocity-partial latent \\
dist.-shaping  & $-\min(\lVert q\ominus Q_1\rVert,\,2)$ & dense, negative \\
\bottomrule
\end{tabular}
\caption{Reward families. Each labels $10^4$ uniformly sampled frames with the
ground-truth reward, spreads them to nodes by inverse-distance $k$-NN ($k{=}8$)
in latent space, runs one fixed-reward value iteration, and rolls out $50$
dataset starts for $50$ environment steps ($H{=}10$ graph steps); single
seed~($42$), paired within-run. TwoRoom: $\gamma{=}0.97$, q75 graph, arena
${\approx}[14,200]^2$, wall band $x\in[104,120]$. Reacher: $\gamma{=}0.95$,
default graph; $\ominus$ is the per-joint wrapped difference.}
\label{appendix:tab:rewdefs}
\end{table*}

\subsection{Function-axis tasks}

The function axis uses the same labeled interface ($10^4$ ground-truth-labeled
frames, inverse-distance $k$-NN $k{=}8$), scored by success at $2\times$ the
official budget over $3$ seeds on each environment's success coordinate (TwoRoom
agent $xy$, Reacher $q$, Cube block position, PushT block pose).
\emph{Multi-goal}: two attractors $A,B$ are the per-half centroids along the
highest-variance coordinate axis, each snapped to its nearest dataset frame,
with reward $\mathbf 1\{c(u)\!\approx\!A\}\vee\mathbf 1\{c(u)\!\approx\!B\}$ and
success the ground-truth coordinate reaching either within tolerance
(Fig.~\ref{appendix:fig:multigoal}). \emph{Reach-avoid}: a per-start goal $g$ at
$+$offset and a hazard $Z$ (a ball at the start--goal midpoint, an absorbing
$-1$ trap), with reward $\mathbf 1\{\approx g\}-\mathbf 1\{\in Z\}$ and success
counting reaching $g$ without ever entering $Z$; the \emph{naive} baseline drops
the $Z$ term. \emph{Loiter}: non-terminal $\mathbf 1\{c(u)\!\in\!R\}$ for a
reachable region $R$, scored as the fraction of steps inside $R$. The graph
flags the degenerate families offline before any rollout: arbitrary manipulation
poses are out of the recorded support (thin $V_H$), and fast control admits no
loitering cycle.

\subsection{Trap protocol}

Each trap instance places two reward attractors of which the decoy is
\emph{closer in latent space} but lies beyond the execution budget from the
start under the recorded dynamics; both controllers receive the identical
node-level reward through the same labeled interface. The probe runs on the DINO-WM representation because on
LeWM's SIGReg-regularized latent the trap is barely constructable: a decoy ends
up latent-closer in only $39.5\%$ of sampled geometries (vs.\ $95\%$ for
DINOv2), and $4{,}000$ sampling attempts produced no valid instance. This is the
quantitative basis for the claim that a dynamics-aware encoder partially resists
the trap on its own, unevenly across backbones.

\subsection{The jepa-wms suite}

PointMaze and Wall come from the jepa-wms release~\citep{terver2025jepawms} and
are evaluated under two protocols: the official in-trajectory protocol
($3$ seeds $\times$ $96$ tasks) and a random-state protocol whose start and goal
are sampled independently, a cross-trajectory distribution. Porting the pipeline
to Wall unmodified, a single-transition consistency check showed the evaluation
environment advancing twice as far as the recorded data, a data--environment
mismatch that we correct by rescaling actions at execution
time~\citep{terver2025jepawms}.

\section{Additional Experiments}
\label{appendix:app:supp}

This section reports the ablations and diagnostics that supplement the main-text
results. Subsections are tagged by the main-text question (Q1--Q4) they
supplement, with one secondary diagnostic and a final subsection of qualitative results.

\subsection{Q2 supplement: one controller architecture across backbones}

Table~\ref{appendix:tab:plug} recasts the backbone-transfer result of Table~1 as a
backbone$\times$domain cross-tabulation and extends it to the jepa-wms
PointMaze/Wall suite~\citep{terver2025jepawms}. One compile-then-solve controller
architecture, with per-domain discount, merge quantile, and executor selected by
the same offline rules, beats each stack's official CEM planner across four
frozen encoders on the four LeWM domains and comes within $1$--$3$ points of the
official planner on PointMaze and Wall (where the CEM figures are quoted from the
jepa-wms release), while the VAE is rejected by the offline
gates before any rollout.

\begin{table*}[!t]
\centering\footnotesize
\setlength{\tabcolsep}{4pt}

\begin{tabular}{@{}ll cccc cc@{}}
\toprule
Backbone (frozen) & Controller & TwoRoom & Reacher & Cube & PushT & PointMaze & Wall \\
\midrule
\multirow{2}{*}{LeWM}
 & CEM      & 85.3\stdv{2.5} & 82.7\stdv{3.4} & 69.3\stdv{9.8} & 89.3\stdv{4.1} & -- & -- \\
 & JEPA-CTS & \textbf{99.3\stdv{1.2}} & \textbf{100.0\stdv{0.0}} & \textbf{97.3\stdv{3.1}} & \textbf{94.0\stdv{2.0}} & -- & -- \\
\cmidrule(lr){1-8}
\multirow{2}{*}{DINO-WM / JEPA-WM}
 & CEM      & 94.0\stdv{2.0} & 57.3\stdv{6.6} & 66.0\stdv{3.3} & 11.3\stdv{1.9} & \textbf{99.0}$^{\ddagger}$ & \textbf{100.0}$^{\ddagger}$ \\
 & JEPA-CTS & \textbf{97.3\stdv{1.2}} & \textbf{100.0\stdv{0.0}} & \textbf{90.7\stdv{3.4}} & \textbf{90.7\stdv{0.9}} & 97.9\stdv{1.0} & 96.9\stdv{2.1} \\
\cmidrule(lr){1-8}
\multirow{2}{*}{I-JEPA (ViT-H/14)}
 & CEM      & 26.7\stdv{2.5} & 10.7\stdv{1.9} & 52.0\stdv{4.9} & 5.3\stdv{0.9} & -- & -- \\
 & JEPA-CTS & \textbf{88.0\stdv{2.0}} & \textbf{100.0\stdv{0.0}} & \textbf{90.7\stdv{4.1}} & \textbf{93.3\stdv{3.4}} & -- & -- \\
\cmidrule(lr){1-8}
\multirow{2}{*}{V-JEPA 2 (ViT-L)}
 & CEM      & 90.0\stdv{2.8} & 50.0\stdv{5.9} & 60.7\stdv{7.4} & 6.0\stdv{1.6} & -- & -- \\
 & JEPA-CTS & \textbf{97.3\stdv{1.5}} & \textbf{98.0\stdv{0.0}} & \textbf{90.0\stdv{1.6}} & \textbf{89.3\stdv{2.5}} & -- & -- \\
\cmidrule(lr){1-8}
VAE & -- & \multicolumn{6}{c}{\emph{rejected by offline gates (posterior collapse)}} \\
\bottomrule
\end{tabular}
\\[2pt]{\scriptsize $^{\ddagger}$Quoted from the jepa-wms release~\citep{terver2025jepawms}; all other cells are our runs.}
\caption{One controller architecture across backbones: success (\%) under each
stack's official in-trajectory protocol (per-domain settings chosen by the
shared offline rules, Table~\ref{appendix:tab:hparams}). The four LeWM domains ($3$ seeds $\times$ $50$
tasks) reproduce Table~1; PointMaze and Wall ($3$ seeds $\times$ $96$ tasks) are
the jepa-wms suite~\citep{terver2025jepawms}, where the CEM column is quoted from
that release ($^{\ddagger}$) and JEPA-CTS compiles the same frozen encoder. Bold
marks the winner per backbone--domain pair; the VAE is rejected by the offline
gates before any rollout.}
\label{appendix:tab:plug}
\end{table*}

Under the official (in-trajectory) protocol JEPA-CTS comes within $1$--$3$ points of each
stack's official CEM (Table~\ref{appendix:tab:plug}, last two columns; CEM quoted) at ${\sim}1.2$
vs.\ ${\sim}100$--$160$\,s/episode. Under the random-state protocol (start and
goal sampled independently, a cross-trajectory distribution) search leads as the
offline oracle predicts: PointMaze $58.3\pm3.7$ vs.\ CEM $82.3$, Wall
$59.4\pm4.5$ vs.\ $63.5$ (DINO-WM predictor) and $75.0$ (JEPA-WM predictor), at
${\sim}75\times$ less per-episode compute. The two Wall CEM numbers share one
frozen encoder and differ only in predictor, yet differ by $11.5$\,pp, while
JEPA-CTS's single compiled graph serves both. The gap therefore comes from the
predictor, which JEPA-CTS never rolls out.

\subsection{Q2 supplement: encoder ablation}

Table~\ref{appendix:tab:encoders} reads the same TwoRoom pipeline on three latent spaces
as a sequence of offline gates, supplementing the encoder-ablation result of the
main text. Each row is an offline gate applied before any closed-loop rollout,
and the final row reports in-trajectory closed-loop success.

\begin{table}[!t]
\centering\footnotesize
\setlength{\tabcolsep}{4pt}

\begin{tabular}{@{}l ccc@{}}
\toprule
Offline gate & LeWM & DINOv2 & VAE \\
\midrule
position probe $R^2$            & .997/.987 & .998/.999 & $-$.00/$-$.00 \\
cross-traj.\ 1-NN dist.\ (med.) & 0.153 & 0.387 & 0.000 \\
merge spread $p_{95}$ (q25)     & 4.5 & 0.7 & -- \\
wall-straddling merges          & 0 & 0 & -- \\
oracle reach.\ q25$\to$q75      & 48$\to$94\% & 54$\to$92\% & -- \\
\midrule
closed-loop success (in-traj.)  & \textbf{99.3$\pm$1.2} & 96.0 & \emph{rejected} \\
\bottomrule
\end{tabular}
\caption{Encoder ablation on TwoRoom: the same pipeline on three latent spaces,
read top-to-bottom as sequential offline gates. Closed-loop: LeWM $3$ seeds,
DINOv2 seed $42$.}
\label{appendix:tab:encoders}
\end{table}

\subsection{Q3 supplement: reward families and $V_H$}

Supplementing the reward-interface result of the main text, on TwoRoom every
labeled-sample family beats matched random (reach--avoid $0.23$ vs $-0.04$,
multi-goal $0.94$ vs $0.20$, stay-region $2.36$ vs $1.44$), whereas on Reacher
the velocity and distance-shaping families barely exceed random ($0.73$ vs
$0.64$; $-13.2$ vs $-13.7$), an exploratory $n{=}3$-seed read rather than a
powered test (Table~\ref{appendix:tab:rewfam}). $V_H(u)$ is the
$H$-step finite-horizon value at node $u$ on the compiled graph, obtained by
truncating value iteration at $H$ sweeps (with $H$ the evaluation budget in
graph steps). A thin $V_H$ at the start node means no recorded path within
budget collects the reward, so the task is flagged infeasible before any action,
and Table~\ref{appendix:tab:rewfam} reports it per family with the trap-layer start-node
band $1.2$--$2.8$ anticipating the budget-limited success rate. Concretely, the
feasibility gate is $V_H(\lambda(o_0))\le10^{-9}$, i.e., numerically zero: for
the nonnegative indicator-style rewards used here this holds exactly when no
rewarded node is reachable from the start within $H$ graph steps, and the test
is independent of reward scale. Dense negative families (e.g., dist.-shaping)
never have $V_H=0$, so the gate does not apply to them and
Table~\ref{appendix:tab:rewfam} omits the corresponding ratio.

\begin{table}[!t]
\centering\footnotesize
\setlength{\tabcolsep}{3.6pt}

\begin{tabular}{@{}ll cc cc@{}}
\toprule
& Family & JEPA-CTS & Random & \makecell{pred.\\$\hat V_H$} & \makecell{realiz.\\ratio} \\
\midrule
\multirow{3}{*}{\rotatebox{90}{\scriptsize TwoRoom}}
& reach--avoid & \textbf{0.23$\pm$0.88} & $-$0.04$\pm$0.94 & 5.0 & 5\% \\
& multi-goal   & \textbf{0.94$\pm$0.97} & 0.20$\pm$0.67 & 4.0 & 23\% \\
& stay-region  & \textbf{2.36$\pm$2.70} & 1.44$\pm$2.61 & 6.5 & 36\% \\
\addlinespace
\multirow{3}{*}{\rotatebox{90}{\scriptsize Reacher}}
& angle-target & \textbf{0.22$\pm$0.68} & 0.09$\pm$0.38 & 1.9 & 12\% \\
& velocity-calm& 0.73$\pm$0.76 & 0.64$\pm$0.69 & 2.4 & 31\% \\
& dist.-shaping& $-$13.2$\pm$4.1 & $-$13.7$\pm$3.7 & $-$5.9 & -- \\
\bottomrule
\end{tabular}
\caption{Test-time reward families, function axis (labeled-samples
interface). $\hat V_H$ is the mean predicted $H$-step graph value at the start;
realized ratio is the mean realized ground-truth return as a fraction of it.
Reacher uses the executor selected by the offline rule; the dense-negative
family's ratio is not meaningful and omitted.}
\label{appendix:tab:rewfam}
\end{table}

\subsection{Q4 supplement: merge radius}

One merge radius per task distribution suffices on TwoRoom: the precise q25
graph wins the official in-trajectory protocol but collapses across
trajectories, where the coarser q75 recovers (Table~\ref{appendix:tab:radius}). These
closed-loop q25 rates exceed the static oracle of Table~\ref{appendix:tab:eps} because
the executor re-localizes every $H$ blocks.

The offline rule has a single pair-dependent ingredient, the reach${\,\ge\,}90\%$
check, while merge spread and wall-straddle are graph-global, computed over all
data independently of any evaluation pair. Splitting the cross-trajectory pairs
into disjoint selection and held-out folds ($100{+}100$, $5$ seeds), the rule
selects the \emph{same} graph (q75) on both folds in $5/5$ seeds, and the
held-out reach at the selection-fold $\eps$ equals the held-out oracle (gap
$0.00\pm0.00$, held-out reach $0.93$, range $0.90$--$0.96$), so the choice
generalizes out of sample. Table~\ref{appendix:tab:eps} shows how $\eps$ trades precision
for directed reachability.

\begin{table}[!t]
\centering\footnotesize
\setlength{\tabcolsep}{6pt}

\begin{tabular}{@{}l ccc@{}}
\toprule
Graph & in-traj.\ $1\times$ & cross $1\times$ & cross $2\times$ \\
\midrule
q25 & \textbf{99.3$\pm$1.2} & 44.0 & 66.0 \\
q75 & 92.0$\pm$2.0 & \textbf{54.7$\pm$5.8} & \textbf{71.2$\pm$5.5} \\
\bottomrule
\end{tabular}
\caption{One merge radius per task distribution (TwoRoom): q25 wins in-trajectory, q75 recovers across trajectories
($3$ seeds $\times\, n{=}200$; q25 cross-trajectory cells single-seed).}
\label{appendix:tab:radius}
\end{table}

\begin{table}[!t]
\centering\footnotesize
\setlength{\tabcolsep}{3.6pt}

\begin{tabular}{@{}l ccccc@{}}
\toprule
$\eps$ & out-deg. & unreach. & oracle $1\times/2\times$ & straddle & spread \\
\midrule
q25 ($0.106$) & $1.2$ & $23/50$ & $32\,/\,48\%$ & $0$ & $4.5$ \\
q50 ($0.153$) & $1.5$ & $9/50$  & $56\,/\,82\%$ & $0$ & $13.0$ \\
q75 ($0.208$) & $2.3$ & $3/50$  & $\mathbf{90\,/\,94\%}$ & $0$ & $12.1$ \\
q90 ($0.266$) & $4.4$ & $4/50$  & $92\,/\,92\%$ & $1$ & $19.2$ \\
\bottomrule
\end{tabular}
\caption{$\eps$ controls directed reachability (TwoRoom; $50$ cross-trajectory
pairs; deterministic offline oracle, single seed). ``Oracle'' is the fraction
reachable on the directed graph within $1\times$/$2\times$ budget; ``spread''
is the $95$th-percentile member-to-centroid distance in position coordinates (a
$\rho_\eps$ proxy, not necessarily monotone in $\eps$ as components reshape while merging). q90 straddles the wall and is discarded.}
\label{appendix:tab:eps}
\end{table}

\subsection{Q4 supplement: reachability oracle by budget}

Table~\ref{appendix:tab:oracle} reports the offline reachability ceiling used for the
``Oracle'' column of Table~4, resolved across execution budgets. Reacher and
Cube climb steeply with budget, whereas PushT admits no $\eps$ that is both
connected and geometrically sound, so its audited supported-reachability
collapses to ${\sim}0$.

\begin{table}[!t]
\centering\footnotesize
\setlength{\tabcolsep}{3.5pt}

\begin{tabular}{@{}l l c cccc@{}}
\toprule
Domain & graph ($\eps$) & unreach. & $1\times$ & $2\times$ & $3\times$ & $4\times$ \\
\midrule
TwoRoom & q75 (0.208) & 3/50    & 90.0 & 94.0 & --   & --   \\
Reacher & q75 (0.109) & 3/200   & 17.0 & 96.5 & 98.5 & 98.5 \\
Cube    & q25 (0.860) & 35/200  & 2.5  & 47.5 & 80.5 & 82.0 \\
PushT   & q50 (0.548) & 200/200 & 0.0  & 0.0  & 0.0  & 0.0  \\
PushT$^{\dagger}$ & q75 (1.409) & 25/200 & 86.0 & 87.5 & 87.5 & 87.5 \\
\bottomrule
\end{tabular}
\caption{Offline directed-reachability oracle by execution budget
(reverse multi-source BFS on the compiled graph; $200$ cross-trajectory pairs,
TwoRoom $50$). The $2\times$ column is the ``Oracle'' column of Table~4. PushT
admits no simultaneously connected and sound $\eps$: q50 reaches $0\%$, and the
connected q75 graph ($^{\dagger}$) reports $87.5\%$ only through merges of
spread $p_{50}{\approx}118$ against a $16$-unit tolerance, so the wall-straddle
audit voids its estimate and the paper reports ${\sim}0$.}
\label{appendix:tab:oracle}
\end{table}

\subsection{Q1 supplement: horizon control}

The horizon columns of Table~4 test whether JEPA-CTS's $2\times$-budget
advantage is merely CEM under-tuned for lookahead: on TwoRoom at $2\times$ budget
we re-run CEM with its planning horizon raised from the official $H{=}5$ to
$H{=}15$ and $H{=}25$, holding the sample budget ($300{\times}30$) and
receding-replan structure fixed. Longer horizons degrade CEM monotonically
($62.7\to46.0\to26.7$) while JEPA-CTS is horizon-free at $71.2$, with an exact
McNemar test ($p{=}1.8{\times}10^{-6}$, $39/46$ discordant pairs favoring the
shorter horizon) pairing CEM $H{=}5$ against $H{=}15$ on the identical $150$
tasks. The $2\times$ advantage is therefore not a lookahead artifact, since raising the
horizon lowers CEM's success. Separately, at the official
($1\times$) budget CEM leads JEPA-CTS on TwoRoom by $5.0$\,pp (exact McNemar
$p{=}.026$).

\subsection{Q4 supplement: executor and lookahead}

Lookahead is considered only where the executor needs single-step grounding, on
the deep velocity-partial chains of Reacher and Wall, and it is enabled there
only when the predictor's offline rollout-MSE ratio clears ${\sim}0.5$. Measured ratios are $0.10$--$0.40$ across the four LeWM domains,
$0.47$ on Wall, and $0.64$ on PointMaze; on shallow-stitching domains the
executor does not query the predictor, and enabling lookahead adds nothing or
hurts (TwoRoom cross, $66\to60$; Table~\ref{appendix:tab:executor}). On the jepa-wms pair,
Wall ($0.47$, licensed) gains $+8.3$\,pp from lookahead while PointMaze
($0.64$, refused) loses $7.3$\,pp when it is forced on. The offline ratio thus
predicts when lookahead helps and when it hurts.

\begin{table}[!t]
\centering\footnotesize
\setlength{\tabcolsep}{3.2pt}

\begin{tabular}{@{}l ccc@{}}
\toprule
Executor & \makecell{TwoRoom\\official} & \makecell{TwoRoom\\cross (q25)}
         & \makecell{Reacher\\cross (q75)} \\
\midrule
commit ($H{=}5$)      & \textbf{100} & \textbf{66} & 7.8$\pm$2.1 \\
commit $+$ look.      & --           & 60          & 13.0 \\
replan every block    & 90           & 50          & 2.5 \\
replan $+$ look.      & --           & 52          & \textbf{29.0$\pm$2.8} \\
\bottomrule
\end{tabular}
\caption{Executor ablation: success (\%) at $2\times$ budget. The winning
executor (bold) flips between shallow stitching (TwoRoom: commit; lookahead
adds nothing or hurts) and deep stitching on velocity-partial latents (Reacher:
per-block lookahead is the velocity recovery channel). TwoRoom official/cross:
seed $42$, $n{=}50$; Reacher commit and replan$+$look.: $3$ seeds $\times$
$n{=}200$, middle rows seed $42$.}
\label{appendix:tab:executor}
\end{table}

\subsection{Secondary diagnostic: metric-imputed edges (support inflation)}

We test the complementary empirical failure mode of proximity imputation. On TwoRoom we
add $k{=}5$-NN proximity edges to the compiled graph and re-run the offline
reachability oracle (Table~\ref{appendix:tab:leak}). No imputed edge crosses the wall
geometrically, yet it marks dozens of tasks unsupported by the recorded graph as
feasible within the evaluation budget, inflating oracle-estimated value by up to
$36\%$. This audits empirical-support inflation. It does not by itself establish
true-dynamics infeasibility, since no imputed edge geometrically crosses the
wall.

\begin{table*}[!t]
\centering\footnotesize
\setlength{\tabcolsep}{6pt}

\begin{tabular}{@{}l cc cc cc@{}}
\toprule
 & \makecell{imputed\\edges} & \makecell{wall\\cross.} &
 \multicolumn{2}{c}{newly budget-feasible ($1\times/2\times$)} &
 \makecell{value infl.\\med (max)} & \makecell{hops\\cut} \\
\midrule
q25 graph & 3.63M & 0 & 111/200 & 100/200 & 0.09 (0.36) & 4 \\
q75 graph & 1.89M & 0 & 25/200  & 14/200  & 0.00 (0.21) & 0 \\
\bottomrule
\end{tabular}
\caption{Effect of metric-imputed edges (TwoRoom, $n{=}200$
cross-trajectory pairs, seed $42$). Adding $k{=}5$-NN proximity edges (the construction of
Prop.~\ref{appendix:prop:leak} with $k{=}5$) never crosses the wall geometrically, yet
marks dozens of pairs feasible relative to the recorded-only graph, inflating
the oracle-estimated value by up to $36\%$.}
\label{appendix:tab:leak}
\end{table*}

\subsection{Q4 supplement: empirical Lipschitz constants}

Table~\ref{appendix:tab:lipschitz} validates Assumption~\ref{appendix:ass:lip} by measuring
$|f_i-f_j|/\lVert z_i-z_j\rVert$ over nearest-latent-neighbor node pairs for a
standardized reward and value: position-defined reach rewards are
latent-Lipschitz on every domain. The velocity-defined reward on Reacher's
velocity-partial latent violates the assumption by ${\sim}200\times$ on the same
graph and metric, the operational boundary of Proposition~\ref{appendix:prop:error} that
the qvel-spread diagnostic flags offline.

\begin{table}[!t]
\centering\footnotesize
\setlength{\tabcolsep}{4pt}

\begin{tabular}{@{}ll cc@{}}
\toprule
Domain & Reward & slope $p_{95}$ (max) & value slope $p_{95}$ \\
\midrule
TwoRoom & reach          & 0.035 (0.088) & 5.98 \\
Reacher & reach          & 0.036 (0.084) & 3.74 \\
Cube    & reach          & 0.071 (0.228) & 1.04 \\
PushT   & reach          & 0.064 (0.820) & 0.00 \\
\midrule
Reacher & velocity-calm  & \textbf{7.35} (35.6) & -- \\
\bottomrule
\end{tabular}
\caption{Empirical Lipschitz constants over nearest-latent-neighbor node pairs
($30$K pairs, $5$ goals/domain; standardized reward and value; slope
$=|f_i-f_j|/\lVert z_i-z_j\rVert$). Position-defined reach rewards are
latent-Lipschitz everywhere. The velocity-defined reward on Reacher's
velocity-partial latent violates the assumption by ${\sim}200\times$; PushT's
value slope is degenerate (no reachable goal in the sample).}
\label{appendix:tab:lipschitz}
\end{table}

\subsection{Q1 supplement: value-iteration convergence}

All solves converged within $332$ sparse sweeps: absorbing goal rewards
terminate at the reachable-set diameter ($\le64$ sweeps), while dense
un-normalized shaping rewards run their full geometric horizon
(Table~\ref{appendix:tab:viconv}). Either way per-task solve cost is negligible against
environment interaction.

\begin{table}[!t]
\centering\footnotesize
\setlength{\tabcolsep}{5pt}

\begin{tabular}{@{}l c cc cc@{}}
\toprule
& & \multicolumn{2}{c}{goal sweeps} & \multicolumn{2}{c}{dense sweeps} \\
\cmidrule(lr){3-4}\cmidrule(lr){5-6}
Domain & $\gamma$ & mean & max & mean & max \\
\midrule
TwoRoom & 0.97 & 18.8 & 22 & 19.0  & 22  \\
Reacher & 0.95 & 26.2 & 31 & 38.7  & 258 \\
Cube    & 0.95 & 50.7 & 55 & 330.5 & 331 \\
PushT   & 0.95 & 51.2 & 64 & 330.9 & 332 \\
\bottomrule
\end{tabular}
\caption{Value-iteration sweeps to tol.\ $10^{-6}$ ($20$ random goals per
domain).}
\label{appendix:tab:viconv}
\end{table}

\subsection{Qualitative results}

\begin{figure}[!t]
\centering
\includegraphics[width=\columnwidth]{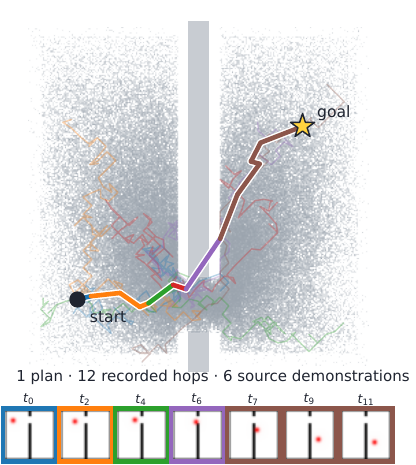}
\caption{Trajectory stitching (real q75 memory). A single
cross-trajectory plan (start $\bullet$, goal $\star$) whose $12$ hops are
recorded transitions lifted from \emph{six different demonstrations} (one color
each; faint lines are the full source demos; grey dots are the $377$K-node
memory). Bottom: the actual dataset frames retrieved along the plan, bordered
by the color of their source demonstration. $\eps$-identity joins the recorded
segments end to end, and no transition is fabricated.}
\label{appendix:fig:stitch}
\end{figure}

\begin{figure*}[!t]
\centering
\includegraphics[width=0.9\textwidth]{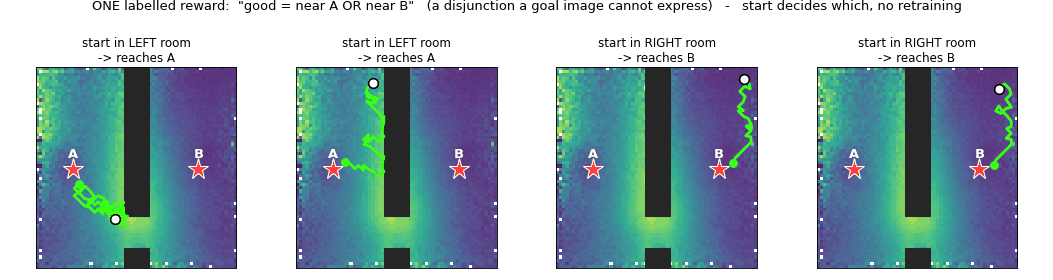}
\caption{Multi-goal value field (TwoRoom). One frozen
graph, one labeled reward ``near $A$ \emph{or} near $B$'': value iteration
yields a two-basin value field and the greedy policy climbs to whichever
attractor its start can reach: left-room starts reach $A$, right-room starts
reach $B$. The disjunction is a test-time input, and the start determines the
behavior, without retraining.}
\label{appendix:fig:multigoal}
\end{figure*}

Figure~\ref{appendix:fig:stitch} shows a single cross-trajectory plan stitched from six
demonstrations, and Figure~\ref{appendix:fig:multigoal} shows the two-basin
value field of a multi-goal reward.

\section{Limitations}
\label{appendix:app:limitations}

We evaluate goal-reaching broadly (four environments, three seeds), and probe
stitching and the reward interface on the domains where geometry is
interpretable; contact-rich manipulation stresses the dataset and
representation, not merely the planner. Four limits bound the
method's scope. (1)~\emph{Deterministic dynamics}: every recorded edge is
treated as the true outcome of its action block; stochastic environments would
need distributional edges and weaker Propositions~1 and~2.
(2)~\emph{Privileged geometry labels}: the wall-straddle audit behind Prop.~1
and the $\eps$-selection uses benchmark-provided position labels; a deployment
without them needs a proxy audit, which we leave open.
(3)~\emph{Task-family radius selection}: $\eps$ is selected by the offline
oracle on the same task family used for evaluation, a sensitivity analysis, not
fully held-out model selection (though the split of Sec.~D generalizes on
TwoRoom). (4)~\emph{Low support, contact-rich dynamics, and partial
observation}: cross-trajectory support, not optimization, is the binding
constraint, and velocity-defined rewards inherit the latent's partial
observability; both are visible offline (thin $V_H$, qvel spread), so these
tasks are declined before acting.